\documentclass[lettersize,journal]{IEEEtran}
\usepackage{amsmath,amsfonts}
\usepackage{array}
\usepackage[caption=false,font=normalsize,labelfont=sf,textfont=sf]{subfig}
\usepackage{textcomp}
\usepackage{stfloats}
\usepackage{url}
\usepackage{verbatim}
\usepackage{graphicx}
\usepackage{booktabs}
\usepackage{cite}
\usepackage{hyperref}

\usepackage{amssymb}
\usepackage[table]{xcolor} 

\usepackage{makecell}
\usepackage{algorithm}
\usepackage{float} 
\usepackage{setspace}
\usepackage{multirow}
\usepackage{algpseudocode}
\hypersetup{hidelinks}

\begin{document}

\title{EmoLoop: A Looped Vision-Language Model for \\ Emotion Recognition and Understanding}

\author{Zijia Song, Zhengyi Ma, Yelin Wang, Haomiao Qiu, Zitong Yu, Yan Li, Miao Zhang
\thanks{Zijia Song, Yelin Wang, Haomiao Qiu, and Miao Zhang are with Harbin Institute of Technology, Shenzhen, China. Zhengyi Ma is with National University of Defense Technology, Changsha, China. Zitong Yu is with Great Bay University, Dongguan, China. Yan Li is with Peng Cheng Laboratory, Shenzhen, China. (Corresponding authors: Miao Zhang; Yan Li.)}
}



\maketitle
\pagestyle{plain}
\thispagestyle{plain}








\begin{abstract}
Emotion recognition and understanding require integrating expressions, behaviors, and scene context to interpret subtle, complex affective cues. However, existing emotion vision-language models (VLMs) are constrained by single-pass forward inference, limiting fine-grained perception and deep reasoning. We therefore propose EmoLoop, a looped VLM that expands representation and reasoning depth via parameter-shared internal iteration without adding backbone layer parameters. Based on inter-layer representation similarity analysis, we construct loop blocks in the middle-to-late visual encoder and middle language decoder layers, combining loop adapters and selective gates for iteration-specific conditioning and adaptive updates. We further design a three-stage training strategy comprising looped decoder pretraining, joint full-model pretraining, and emotion-focused post-training to progressively adapt the model to emotion reasoning. In addition, a lightweight confidence head enables token-level early exit by assessing token representations after each iteration to allocate computation on demand during inference. Experiments on EmoAnalysis and general multimodal benchmarks show that EmoLoop outperforms existing methods in both emotion recognition and understanding while balancing computational efficiency, further validating the effectiveness of the module and training designs.
\end{abstract}


\section{Introduction}
Emotion is an integral part of human communication, conveying feelings and attitudes toward a given situation and shaping how participants interpret one another’s intentions~\cite{yuan2026multi}. The ability to perceive and analyze emotional meaning from multimodal information is essential for effective human-computer interaction~\cite{le2026reinforce,chaubey2026avere}. Emotion recognition aims to identify the expressed emotions, whereas emotion understanding further requires examining the supporting cues and interpreting their underlying causes within a specific context~\cite{zhang2026mme,luo2026unveiling,song2026bridging}. Improving these capabilities is fundamental to enabling intelligent systems to perceive user states, understand communicative intentions, and respond appropriately, which remains a central research focus in affective computing~\cite{wang2026uni,wu2026facial,xing2026emo}.

Recognizing emotions from visual cues and explaining their causes requires models to connect local facial expressions and human behavior with the surrounding scene context~\cite{chen2025uniemox}. Existing approaches typically build on pretrained vision-language models (VLMs), adapting their general visual perception and language generation capabilities to emotion recognition and understanding tasks through emotion-focused instruction tuning or domain knowledge distillation~\cite{chaubey2026face,lee2025emovlm,wang2026uni}. 
Although they enhance models’ ability to perceive and interpret emotional cues, subtle emotional expressions and conflicting signals from facial expressions, behavior, and scenes remain substantial challenges for models that rely on the inherent reasoning capabilities of existing VLMs. Addressing these challenges requires deeper contextual integration of multimodal evidence and semantic reasoning to produce well-grounded affective analyses~\cite{sun2026emomm,chen2026smmu}.

\begin{figure}[!t]
\centering
\includegraphics[width=1\linewidth]{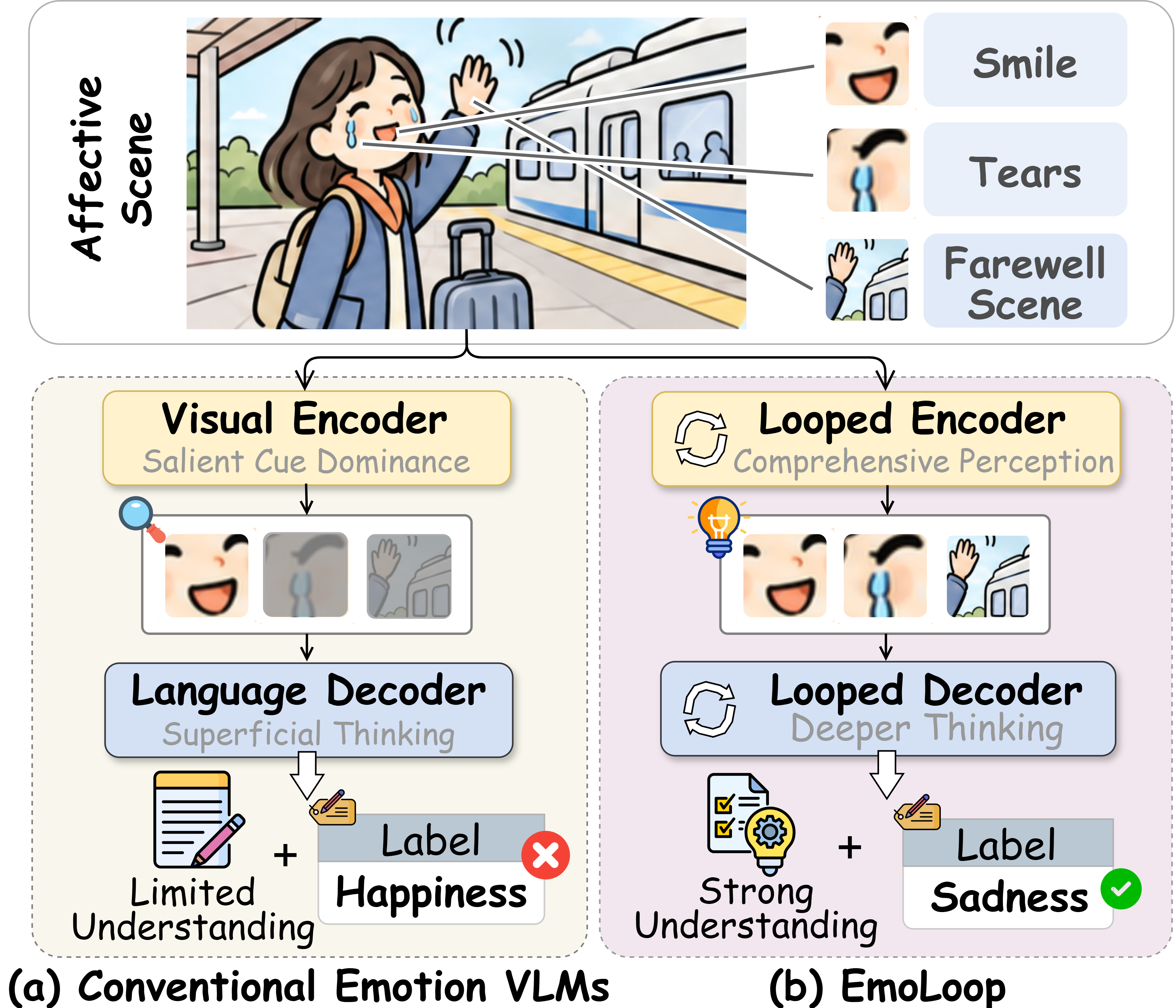}
\vspace{-1.8em}
\caption{Conceptual comparison between conventional emotion VLMs and the proposed EmoLoop. (a) Conventional emotion VLMs process visual and linguistic representations in a single forward pass, potentially overlooking subtle affective cues and contextual information. (b) EmoLoop introduces iterative processing in both the visual encoder and language decoder, enabling progressive refinement of emotional cues and contextual reasoning.}
\vspace{-1.6em}
\label{fig:intro}
\end{figure}

Looped models provide a new way for enhancing reasoning through repeated execution of network layers with shared parameters, enabling iterative refinement of intermediate representations and increasing effective computational depth without introducing additional parameters~\cite{lab2026nanbeige4,you2026improving,yang2026loopcoder}. This mechanism is beneficial for emotion recognition and understanding. When scenes and emotional meanings are ambiguous, the initial iteration examines different cues and integrates relevant evidence to form a foundational judgment. Subsequent iterations refine the perception of emotion-relevant details while providing greater reasoning depth to progressively improve contextually grounded explanations.
However, existing looped models mostly apply looping only to the decoder~\cite{qian2026loopvl}, overlooking iterative perception of subtle cues in the visual encoder. Moreover, they rely on simple discrete loop-index conditioning and lack selective cross-iteration fusion, leading to unstable representation updates. Furthermore, most looped models are designed for general tasks and are not directly suited to emotion recognition and understanding. How to train looped architectures to retain prior general knowledge while transferring to the emotion domain remains underexplored.

Therefore, we propose EmoLoop, the first looped vision-language model for emotion recognition and understanding, and Fig.~\ref{fig:intro} illustrates the conceptual comparison between conventional emotion VLMs and proposed EmoLoop. To be specific, we first analyze the similarity of representations across layers in pretrained VLMs as they process emotion tasks, which guides the selection of layer ranges for reuse in both the visual encoder and the language decoder. Through organizing the selected layers into loop blocks with shared parameters across iterations, we introduce iterative refinement in both encoding and decoding processes. The loop adapter uses a loop index and a learnable functional vector to inject the condition for different iterations, while the selective gate adaptively controls how new information updates the existing representations.
To adapt the looped model to emotion tasks, we adopt a three-stage training strategy. We first pretrain the looped decoder on general image-text data, then introduce looping into the visual encoder and jointly optimize the full model. These two stages allow the model to adapt progressively to the looped architecture while aligning visual content with its associated semantics. We then post-train the model on emotion reasoning data to refine representations across iterations and transfer its capacity to emotion recognition and understanding. At inference, a lightweight confidence head determines whether a token’s representation requires further refinement after each iteration, enabling token-level early exit and allocating additional computation only where needed.

Our contributions can be summarized as follows:

\begin{itemize}
    \item We propose EmoLoop, the first looped vision-language model for emotion recognition and understanding. Guided by inter-layer representation similarity analysis of pretrained VLMs, we construct parameter-shared loop blocks in both the visual encoder and language decoder, incorporating loop adapters for iteration-specific conditioning and selective gates for adaptive feature updates.

    \item We develop a three-stage training strategy comprising looped decoder pretraining, distribution-regularized joint pretraining, and monotonicity-constrained emotion post-training to progressively adapt looped reasoning to emotion tasks. In addition, we introduce a token-level early-exit mechanism with a lightweight confidence head to allocate iterative computation on demand during inference.

    \item Extensive experiments validate the effectiveness of EmoLoop. It improves emotion recognition accuracy by 4.39\% over Uni-EmoAgent and achieves consistent gains across all emotion understanding metrics, while also demonstrating strong computational efficiency and generalization on general multimodal benchmarks.
\end{itemize}


\section{Related Works}

\subsection{Multimodal Emotion Reasoning}


Multimodal Large Language Models (MLLMs) advance Multimodal Emotion Reasoning (MER) by unifying cross-modal perception and reasoning~\cite{li2026emoicl,yuan2026multi}. Early instruction-tuning methods, including EmoVIT~\cite{xie2024emovit}, Emotion-LLaMA~\cite{cheng2024emotionllama}, and AffectGPT~\cite{lian2025affectgpt}, align affective cues via specialized encoders and emotion corpora, while Emosym~\cite{zhu2025emosym} unifies emotional understanding and generation via latent reasoning. Recently, RL-based frameworks such as R1-Omni~\cite{zhao2025r1omni}, AffectGPT-R1~\cite{lian2025affectgptr1}, OPPO~\cite{han2026oppo}, and MER-R1~\cite{han2026merr1} enhance omni-modal reasoning, whereas Facial-R1~\cite{wu2026facial} and EEmo-Logic~\cite{gao2026eemologic} apply GRPO to align facial action-unit reasoning and unify categorical-dimensional assessment. Beyond post-training, EmoCaliber~\cite{wu2025emocaliber} calibrates emotion confidence, training-free methods such as SEPM~\cite{fang2025sepm}, WETR~\cite{liu2026wetr}, and Layer Roles Matter~\cite{huang2026layerroles} refine tokens or rebalance layer-wise modality contributions during inference, and Uni-EmoAgent~\cite{wang2026uni} bridges affective understanding and emotional generation via multi-agent collaboration. However, these approaches still rely on rigid, single-pass fixed-depth computation, struggling to resolve subtle, ambiguous emotional cues. This motivates introducing looped computation into MLLMs to iteratively refine latent emotional representations without parameter scaling or verbose generation.

\vspace{-0.3em}
\subsection{Looped Models}


Looped models increase effective computational depth without proportionally scaling parameters by repeatedly executing shared modules. Universal Transformer introduces depth-wise recurrence, while Huginn and Ouro scale iterative computation to latent language reasoning~\cite{universal_transformer,huginn,ouro}. Relaxed Recursive Transformers, LoopCoder, and LoopRes adapt pretrained dense LLMs into looped architectures via weight sharing, continued training, and windowed loop-aware residuals~\cite{rrt,loopcoder,loopres}. Mixture-of-Recursions and LoopFormer study adaptive depth, whereas Parcae addresses training instability~\cite{mor,loopformer,parcae}. In vision and multimodal reasoning, LoopViT and Block-Recurrent Dynamics explore visual recurrence~\cite{loopvit,blockrecurrent}, HIVE integrates hierarchical visual cues into latent loops~\cite{hive}, and LoopVL extends looped Transformers to vision-language modeling via shared-parameter Module-Loop and Model-Loop updates~\cite{qian2026loopvl}. However, existing models predominantly target general-purpose tasks and cannot be directly applied to emotion recognition and understanding; how to jointly adapt pretrained vision encoders and language decoders into looped architectures that inherit general knowledge while effectively transferring to the affective domain remains underexplored.

\section{Method}

\begin{figure*}[!t]
\centering
\includegraphics[width=1\textwidth]{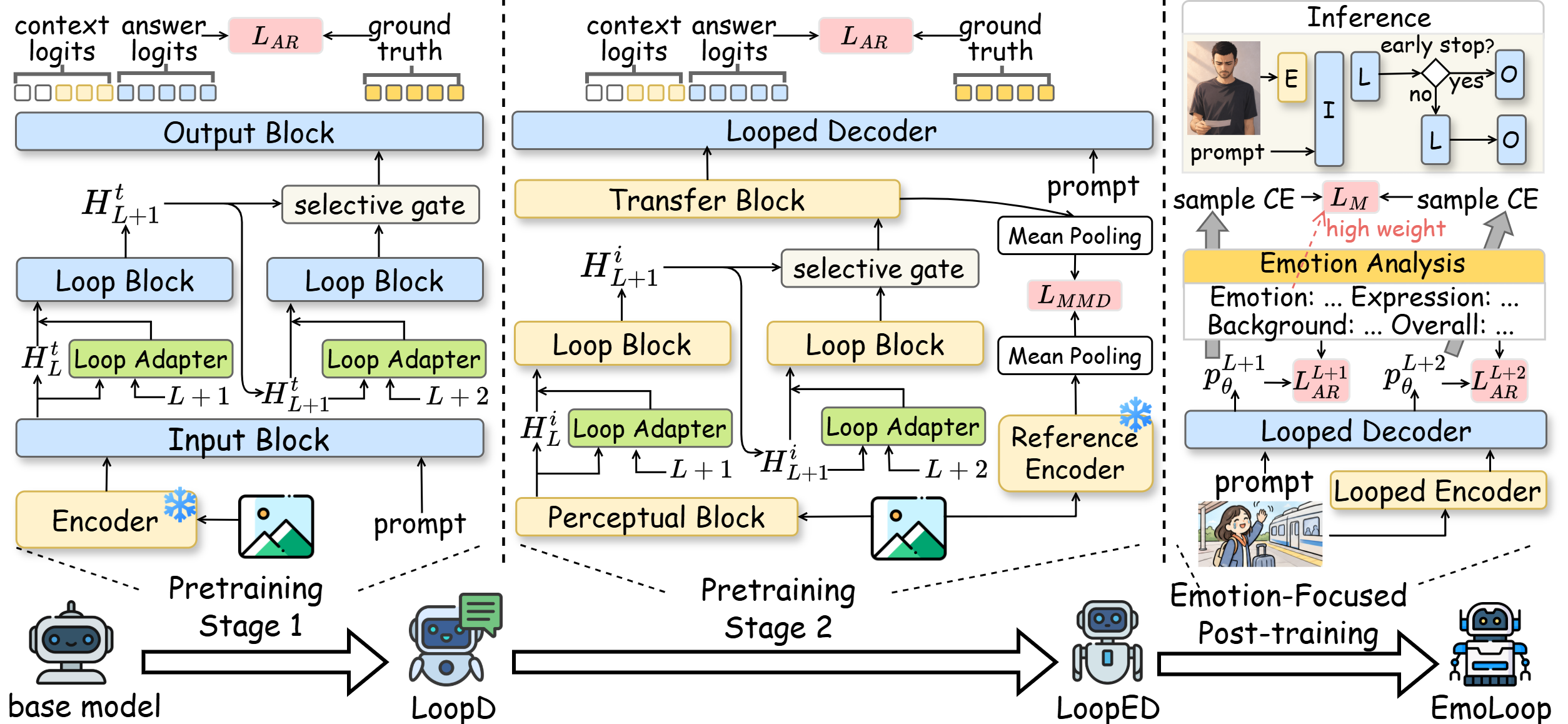}
\vspace{-1.6em}
\caption{Overview of EmoLoop. We progressively develop a looped architecture for emotion tasks through pretraining and emotion-focused post-training. First, the decoder is converted into a looped architecture, and trained with an autoregressive loss to obtain LoopD. We then extend looping to the encoder and jointly optimize all model parameters, combining autoregressive supervision with an MMD loss that stabilizes visual representations. During emotion-focused post-training, each decoder iteration is trained to support generation through its predictive distribution (i.e., $p_\theta^{L+1}\!$ and $p_\theta^{L+2}$), while $\mathcal{L}_{M}$ encourages better overall performance in the subsequent loop, yielding EmoLoop. A token-level early-exit mechanism further enables on-demand computation during inference. \colorbox[HTML]{FFF2CC}{Yellow} and \colorbox[HTML]{CCE5FF}{blue} indicate encoder and decoder modules. During inference, E, I, L, and O denote Looped Encoder, Input, Loop, and Output Blocks.}
\vspace{-1.2em}
\label{fig:framework}
\end{figure*}

\subsection{Overview}
Emotion recognition and understanding require fine-grained perception and contextual reasoning to interpret subtle or ambiguous affective cues. We therefore propose EmoLoop, which introduces iterative refinement into visual encoding and language decoding, and progressively enhances performance through a three-stage training strategy.
The framework is illustrated in Fig.~\ref{fig:framework}. Specifically, we first characterize the encoder and decoder through inter-layer representation cosine similarity, which informs the selection of loop intervals (Section~\ref{sec:3.b}). By introducing loop blocks, loop adapters, and selective gates, we devise a three-stage training procedure and progressively enhance the looped architectures (Section~\ref{sec:3.c}). After training the looped model, we introduce a token-level early-exit mechanism supervised by prediction errors relative to the ground-truth targets (Section~\ref{sec:3.d}).

\begin{figure}[!t]
\centering
\includegraphics[width=1\linewidth]{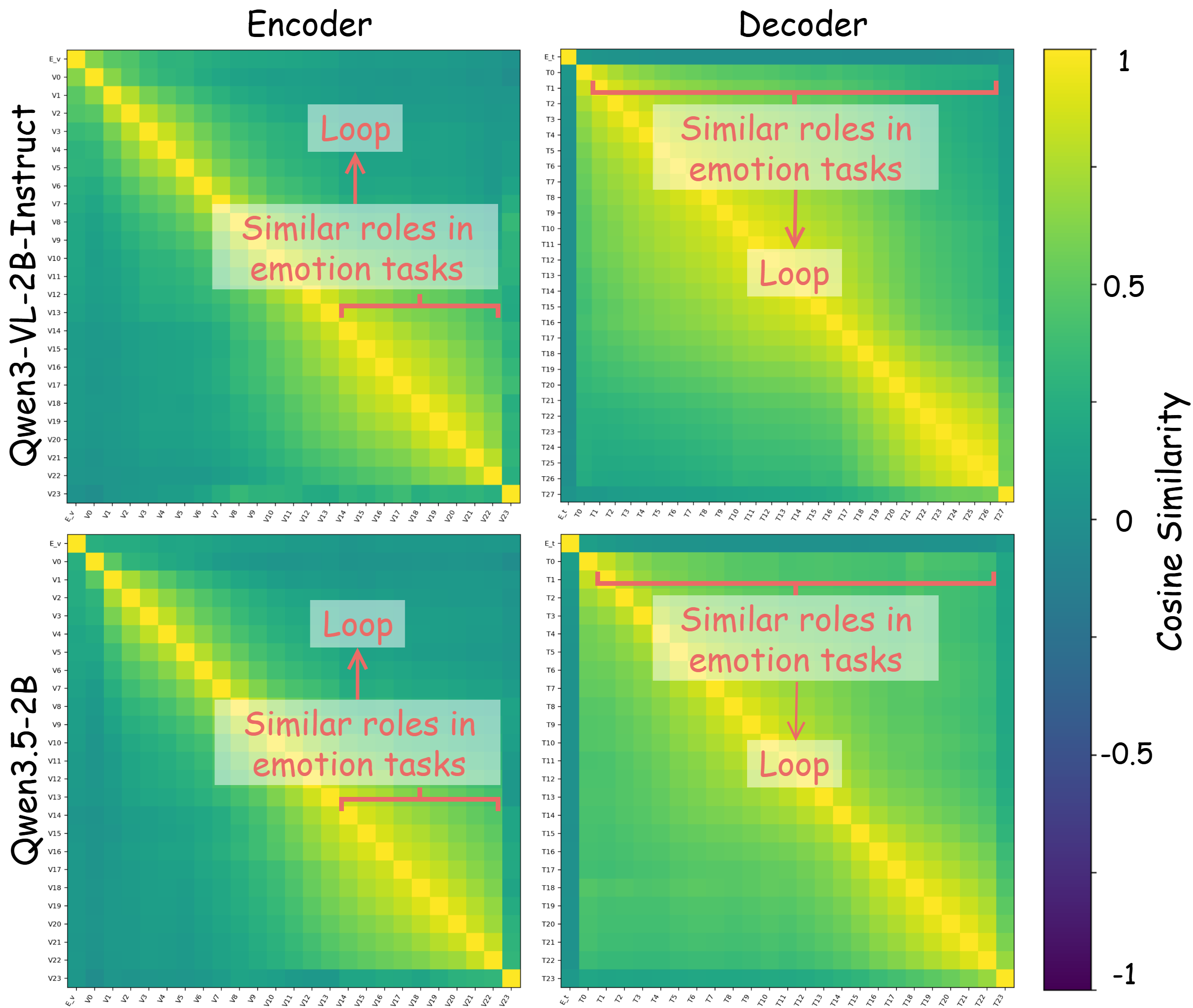}
\vspace{-1.3em}
\caption{Cosine similarity analysis of encoder and decoder representations across different VLMs.}
\vspace{-1.2em}
\label{fig:preliminary_analysis}
\end{figure}

\subsection{Preliminary Analysis of Inter-Layer Representations}
\label{sec:3.b}
To identify layer ranges suitable for looping for emotion tasks, we randomly sample $1000$ examples from EmoAnalysis~\cite{wang2026uni} to construct a calibration set and extract intermediate representations from each encoder and decoder layer with all parameters frozen. We compute cosine similarities between representations at corresponding visual patch positions in the encoder and token positions in the decoder across layers. These similarities are first averaged over valid positions within each sample to obtain sample-level inter-layer similarities, then averaged across the calibration set to construct the overall inter-layer representation similarity matrices as follows:
\begin{equation}
\small
\mathcal{S}^{a}_{u,w}
\!=\!
\frac{1}{|\mathcal{D}_{\mathrm{cal}}|}
\!\sum\limits_{i\in\mathcal{D}_{\mathrm{cal}}}\!
\frac{1}{|\Omega_i^{a}|}
\!\sum\limits_{q\in\Omega_i^{a}}\!
\frac{
\langle h^{a}_{i,u,q},h^{a}_{i,w,q}\rangle
}{
\|h^{a}_{i,u,q}\|_2
\|h^{a}_{i,w,q}\|_2
},
a\in\{\mathrm{enc},\mathrm{dec}\}.
\end{equation}
Here, $\mathcal{D}_{\mathrm{cal}}$ is the calibration set, $u,w$ are layer indices, and $h^{a}_{i,u,q}$ is the representation at position $q$ in layer $u$ of module $a$ for the $i$-th sample. $\Omega_i^{a}$ denotes the set of valid patch or token positions. Averaging over positions within each sample and then across samples ensures that each sample contributes equally to the final statistic, regardless of sequence length.

The analysis results are presented in Fig.~\ref{fig:preliminary_analysis}, where both axes index model layers and brighter cells indicate higher mean cosine similarity between the corresponding layers. Both models exhibit a stage-wise similarity structure, with contiguous high-similarity regions in the middle-to-late encoder layers and strong inter-layer consistency in the middle decoder layers. By normalizing representation magnitudes, cosine similarity characterizes directional consistency across layers, providing insight into functional roles of layers \cite{park2026loopus,madinei2026interlace} and an empirical basis for identifying layer ranges which are potential for computational reuse.

The early layers of the visual encoder progressively extract and integrate perceptual information at different granularities, while the middle-to-late layers focus more on emotion aggregation and understanding of the established visual content. This processing emphasis leads to continued refinement of related emotion semantics in middle-to-late layers, yielding high directional consistency \cite{chen2025multimodal}. In the decoder, early layers focus on visual grounding, while middle layers support cross-modal integration and semantic reasoning, progressively forming task-relevant representations from the available context \cite{yu2025multimodal,fan2025visipruner}. The final layers primarily prepare representations for output. Accordingly, the high-similarity regions in the middle decoder layers can be interpreted as successive representational refinement within related reasoning processes.
Based on these observations, we construct loop blocks from the middle-to-late encoder layers and the middle decoder layers, which exhibit directional continuity and related processing roles. By reusing the selected layers, we increase reasoning depth without introducing additional layer parameters.

Furthermore, prior work suggests that the second iteration accounts for most of the effective representation refinement, while additional iterations may yield diminishing returns and oscillatory updates \cite{yang2026loopcoder}. To balance representation refinement and computational cost, we set the default number of loop block iterations to two.

\vspace{-1em}
\subsection{Looped Architecture and Training Strategy}
\label{sec:3.c}
Our training strategy comprises three stages. We first construct the looped decoder and adapt iterative reasoning through general multimodal dataset. In the second pretraining stage, the entire looped model is trained with all parameters updated. Post-training on emotion dataset further optimizes the loop-based emotion reasoning logic.

\begin{figure}[!t]
\centering
\includegraphics[width=1\linewidth]{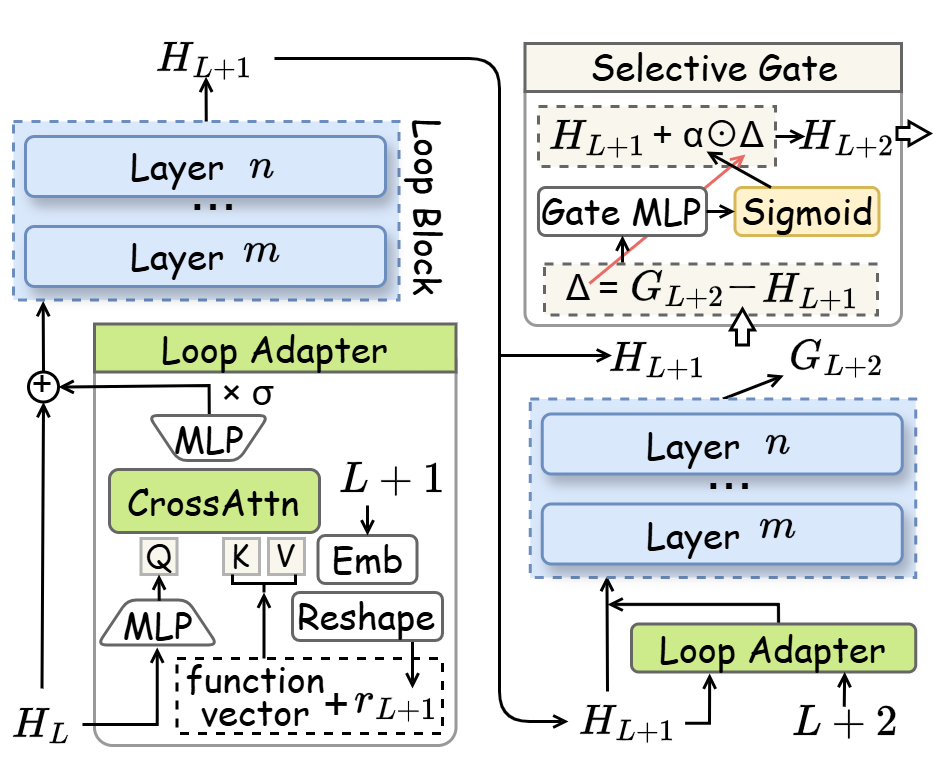}
\vspace{-1.9em}
\caption{Detailed illustration of the looped decoder. Loop adapter specifies the functional role of each loop block, while different loop blocks share the same weights. Through selective gate, the second loop block modulates the updates to further refine the representations produced by the first block.}
\vspace{-1.2em}
\label{fig:module}
\end{figure}

\subsubsection{Looped Decoder Design and Pretraining}
The decoder is central to cross-modal reasoning, and autoregressive generation in VLMs. Accordingly, this stage aims to adapt the decoder to reasoning through repeated execution of shared layers under stable visual representations. We freeze the original visual encoder, and employ continual pretraining for decoder with a looped architecture. Specifically, we repeatedly execute the same set of loop blocks within the selected range of decoder layers. A lightweight loop adapter is applied before each iteration, and a selective gate modulates the representation updates at each position after the iteration. The detailed architecture of looped decoder is shown in Fig.~\ref{fig:module}.

For the $(L+1)$-th loop iteration, the functional vector $V_{\mathrm{func}}$ serves as a shared, stage-independent functional prior, providing a common functional basis for the loop blocks across iterations in the decoding task. To condition the same set of shared layers on distinct loop iterations, we use $L+1$ as a discrete index into a learnable embedding table and reshape the retrieved embedding to obtain the loop-stage embedding $r_{L+1}$, and get the conditional context $C_{L+1}$ as follows: 
\begin{equation}
    r_{L+1} = \operatorname{reshape}(\operatorname{Emb}[L+1]) \qquad C_{L+1} = V_{\mathrm{func}} + r_{L+1}
\end{equation}
where $\operatorname{Emb}[\cdot]$ denotes the embedding function. $r_{L+1}$ identifies the current loop stage, allowing the model to learn stage-specific behavior while retaining the shared functional prior.
The loop adapter takes the current hidden states $H_L$ and the iteration-specific context $C_{L+1}$ as input. Motivated by the observation that high-dimensional representations often exhibit low-dimensional intrinsic structure encoding semantic information \cite{lee2025shared}, the adapter first projects the hidden states into a low-dimensional latent space. This design reduces computational overhead while retaining key information for interaction and limiting direct perturbations to the original high-dimensional representations. The complete forward computation of the adapter is formulated as follows:
\begin{equation}
\label{eq:loop_adapter}
\begin{aligned}
    &\operatorname{LoopAdapter}(H_L,C_{L+1})=H_L+\\
    & \quad\sigma\,
    f_{\mathrm{up}}\!\left(
        \operatorname{MHA}\left(
            f_{\mathrm{down}}(H_L),
            f_{\mathrm{norm}}(C_{L+1}),
            f_{\mathrm{norm}}(C_{L+1})
        \right)
    \right),
\end{aligned}
\end{equation}
where $f_{\mathrm{down}}(\cdot)$ denotes a down-projection MLP, and $C_{L+1}$, normalized by LayerNorm $f_{\mathrm{norm}}(\cdot)$, serves as both the key and value. $\operatorname{MHA}(\cdot,\cdot,\cdot)$ indicates multi-head cross-attention, whose output is mapped back to the original hidden space through the up-projection MLP $f_{\mathrm{up}}(\cdot)$ to form the adapter’s residual update. The scaling factor $\sigma$ controls the update magnitude and is held constant.
Compared with conventional looping approaches that directly condition on discrete loop indices, our method injects a stable functional representation into the hidden states while incorporating fine-grained ordering information through loop-stage embeddings. This design maintains consistency across iterations and alleviates reliance on a single discrete index to learn loop semantics, improving the training stability of the looped architecture.

We group layers indexed from $m$ to $n$ into a loop block, with all layers sharing the same parameters across iterations. As illustrated in Fig.~\ref{fig:module}, at iteration $L+1$, the loop adapter conditions the input hidden states $H_L$ on $C_{L+1}$, after which the shared layers are applied sequentially to produce $H_{L+1}$. At iteration $L+2$, the block takes $H_{L+1}$ as input and repeats the same sequence of shared layers under a different iteration-specific condition $C_{L+2}$, yielding $G_{L+2}$ as follows:
\begin{equation}
\begin{aligned}
    H_{L+1}&=\operatorname{LoopBlock}\!\left(\operatorname{LoopAdapter}(H_L,C_{L+1})\right), \\
    G_{L+2}&=\operatorname{LoopBlock}\!\left(\operatorname{LoopAdapter}(H_{L+1},C_{L+2})\right),
\end{aligned}
\end{equation}
where $L+1$ and $L+2$ denote the state indices of two consecutive loop iterations rather than the original layer indices. Repeated execution of the loop block could increase reasoning depth without introducing additional parameters.

The effect of $G_{L+2}$ varies across tokens and hidden channels, and indiscriminately adding it to $H_{L+1}$ may lead to unstable updates. We therefore introduce a selective gate that derives token-wise and channel-wise gating coefficients from each token’s update vector:
\begin{equation}
    \alpha=
    \operatorname{sigmoid}\!\left(\operatorname{Gate~MLP}(G_{L+2}-H_{L+1})
    \right),
\end{equation}
where $\operatorname{Gate~MLP}(\cdot)$ operates on the difference between $G_{L+2}$ and $H_{L+1}$, and $\operatorname{sigmoid}(\cdot)$ produces a separate gating value $\alpha_{b,t,j}$ for each sample $b$, token $t$, and channel $j$. The final output is given by:
\begin{equation}
    H_{L+2}=H_{L+1}+\alpha\odot(G_{L+2}-H_{L+1}),
\end{equation}
where $\odot$ denotes element-wise multiplication. Values of $\alpha$ close to $0$ preserve the $(L+1)$-iteration representations, whereas values close to $1$ incorporate more of the updates from the $L+2$ reasoning iteration. Tokens at different positions may require varying degrees of refinement, while different hidden channels also encode semantic, syntactic, or multimodal alignment information. The selective gate suppresses unhelpful updates while retaining enhancements for tokens and channels that require additional reasoning, providing greater adaptability than fixed residual gating.

We construct a looped architecture on pretrained decoder and apply continual pretraining with autoregressive loss to learn reasoning through repeated execution of shared layers. Specifically, the hidden states $H_{L+2}$, obtained through selective gate fusion, pass through the Output Block and language modeling head to produce the predictive distribution over target tokens. Given a target sequence $y_{1:T}$, the autoregressive cross-entropy loss is defined as follows:
\begin{equation}
\mathcal{L}_{\mathrm{AR}}
=-\sum_{t=1}^{T}m_t
\log p_{\theta}\!\left(y_t\mid y_{<t},\,x,\,v\right),
\label{l_ar}
\end{equation}
where $m_t\in\{0,1\}$ is a supervision mask that excludes input prompts, padding positions, and visual special tokens, restricting the loss to the target text. $x$ and $v$ denote the prompt and visual input, respectively, and $\theta$ denotes the trainable parameters of looped decoder. During this stage, the visual encoder remains frozen, allowing the decoder to adapt to the looped architecture under stable visual representations while the selective gate learns to integrate the representation updates across iterations. The resulting model, LoopD, serves as the initialization for subsequent joint training of the entire model.

\subsubsection{Joint Looped Architecture and Pretraining}
Building on LoopD, we further convert the visual encoder into a looped architecture and jointly train all parameters of the entire model. Specifically, we construct a loop block from a range of later encoder layers $[m_v,n_v]$, as these layers serve similar functions. The encoder follows the same looping procedure as the decoder, with a loop adapter providing iteration-specific conditioning and a selective gate modulating representation updates. The forward propagation is shown as follows:
\begin{equation}
\begin{aligned}
Z_{L+1} &= F^{\mathrm{enc}}_{\phi}\!\left(
\operatorname{LoopAdapter}_{\mathrm{enc}}
(Z_L,C^{\mathrm{enc}}_{L+1})
\right), \\
Z_{L+2} &= Z_{L+1}+\operatorname{SelectiveGate}_{\mathrm{enc}}\\
&\!\left(
F^{\mathrm{enc}}_{\phi}\!\left(
\operatorname{LoopAdapter}_{\mathrm{enc}}
(Z_{L+1},C^{\mathrm{enc}}_{L+2})
\right)-Z_{L+1}
\right),
\end{aligned}
\end{equation}
where $Z_L$ denotes the intermediate visual representations, $C^{\mathrm{enc}}_{L+1}$ and $C^{\mathrm{enc}}_{L+2}$ are the contexts for the looped encoder, and $F^{\mathrm{enc}}_{\phi}$ denotes the loop block. The updated visual representations pass through the remaining encoder layers and the visual projection module before being fed into the looped decoder alongside the text prompt embeddings. 
The complete forward procedure of looped architecture is presented in \textbf{Appendix~A} of the Supplementary Material.

Introducing loops into the encoder and jointly training all parameters alters the visual representations. Optimizing solely with an autoregressive objective may cause the visual encoder to deviate from its original representation distribution as it adapts to the looped architecture and decoding task. We therefore introduce maximum mean discrepancy (MMD) as a visual representation regularizer, using the original pretrained encoder as a reference to constrain distributional drift in the looped encoder. Unlike token-wise or sample-wise mean squared error constraints, MMD aligns distributions without enforcing element-wise agreement between corresponding representations, allowing flexibility for adaptation. Moreover, nonlinear kernels capture distributional differences beyond the means of the original features, without requiring an additional discriminator or adversarial optimization.
Specifically, we adopt the original VLM’s visual encoder as a frozen reference model \(E_{\mathrm{ref}}\) and denote the looped encoder by \(E_{\mathrm{loop}}\). Given the same batch of images \(\{v_i\}_{i=1}^{B}\), both encoders extract token-level representations before visual projection:
\begin{equation}
\begin{aligned}
s_i
=\frac{1}{N_i}\sum_{q=1}^{N_i}
\left[E_{\mathrm{loop}}(v_i)\right]_q, \quad
t_i
=\frac{1}{N_i}\sum_{q=1}^{N_i}
\left[\operatorname{sg}\!\left(
E_{\mathrm{ref}}(v_i)
\right)\right]_q,
\end{aligned}
\end{equation}
where \(i\in\{1,\ldots,B\}\), \(B\) is the batch size, and \(N_i\) is the number of valid visual tokens in the \(i\)-th image. Both encoders produce outputs in \(\mathbb{R}^{N_i\times d}\), where \(d\) is the representation dimension. \([\cdot]_q\) denotes the representation of the \(q\)-th visual token, and \(\operatorname{sg}(\cdot)\) denotes the stop-gradient operation. Mean pooling over the visual token dimension yields image-level representations \(s_i,t_i\in\mathbb{R}^{d}\), which serve as the units for subsequent distribution alignment.

Let \(P_{\mathrm{loop}}\) and \(P_{\mathrm{ref}}\) denote the distributions of image-level representations from the looped and reference encoders, respectively. MMD maps these representations into the reproducing kernel Hilbert space (RKHS) \(\mathcal{H}_k\) through the feature map \(\psi\) associated with kernel \(k\), and measures the distance between the kernel mean embeddings of the distributions:
\begin{equation}
\begin{aligned}
\operatorname{MMD}^{2}
(P_{\mathrm{loop}},P_{\mathrm{ref}})
&=
\left\|
\mathbb{E}_{s\sim P_{\mathrm{loop}}}[\psi(s)]
-
\mathbb{E}_{t\sim P_{\mathrm{ref}}}[\psi(t)]
\right\|_{\mathcal{H}_k}^{2},
\\
k(a,b)
=
\langle\psi(a)&,\psi(b)\rangle_{\mathcal{H}_k}
=
\exp\!\left(
-\frac{\|a-b\|_2^2}{2\sigma_k^2}
\right),
\end{aligned}
\end{equation}
where \(k(a,b)\) is a Gaussian kernel and \(\langle\cdot,\cdot\rangle\) denotes the inner product. The kernel bandwidth \(\sigma_k>0\) controls sensitivity to distances between representations and is set to \(0.5\) by default. The kernel allows distributional discrepancies in the RKHS to be computed without explicitly constructing the high-dimensional feature map. For each training batch, we adopt a biased empirical estimate of squared MMD as the regularization loss:
\begin{equation}
\small
\begin{aligned}
\mathcal{L}_{\mathrm{MMD}}
&=\widehat{\operatorname{MMD}}^{2}
  (P_{\mathrm{loop}},P_{\mathrm{ref}}) =
\left\|
\frac{1}{B}\sum_{i=1}^{B}\psi(s_i)
-
\frac{1}{B}\sum_{i=1}^{B}\psi(t_i)
\right\|_{\mathcal{H}_k}^{2}\\
&=
\frac{1}{B^2}\sum_{i,j=1}^{B}
\Bigl[
k(s_i,s_j)+k(t_i,t_j)-2k(s_i,t_j)
\Bigr],
\end{aligned}
\end{equation}
where $\widehat{\operatorname{MMD}}^{2}$ denotes the biased empirical estimate of squared MMD over the current training batch, and $|\cdot|_{\mathcal{H}_k}$ indicates the RKHS norm. The indices $i,j\in\{1,\ldots,B\}$ range over all images in the batch. The terms $k(s_i,s_j)$, $k(t_i,t_j)$, and $k(s_i,t_j)$ denote kernel similarities between representations within the looped encoder, within the reference encoder, and across the two encoders, respectively.
Through image-level distribution alignment, the MMD regularizer constrains excessive drift in visual representations relative to the frozen reference encoder’s representation distribution. The overall training objective is defined as follows:
\begin{equation}
    \mathcal{L}_{\mathrm{Joint}} = \mathcal{L}_{\mathrm{AR}}
    +\lambda_{\mathrm{MMD}}\mathcal{L}_{\mathrm{MMD}},
\end{equation}
where $\lambda_{\mathrm{MMD}}$ is set to $1$ by default to control the strength of the distributional constraint, and $\mathcal{L}_{\mathrm{MMD}}$ applies only to the looped encoder. The autoregressive loss follows the definition in Eq.~(\ref{l_ar}), with gradients propagating through the looped decoder to the visual encoder to jointly optimize both components and their loop modules. This joint optimization allows the looped encoder and decoder to adapt to one another, yielding LoopED as the initialization for subsequent post-training to refine emotion reasoning across loop iterations.

\subsubsection{Emotion-Focused Post-Training}

The first two stages adapt the encoder and decoder to the looped architecture, aligning general visual content with its associated semantic relationships. Post-training then develops emotion reasoning capabilities and further optimizes the reasoning flow across loop blocks.
Specifically, images are processed by the looped encoder, and the resulting visual representations are projected and fed into the looped decoder alongside the prompt embeddings. 
We pass the first-iteration output $H_{L+1}$ and the second-iteration output $H_{L+2}$ through the same Output Block and language modeling head to obtain two predictive distributions:
\begin{equation}
\begin{aligned}
p_{\theta}^{L+1}
&=\operatorname{softmax}\!\left(
\operatorname{LMHead}\!\left(\operatorname{OutputBlock}(H_{L+1})\right)
\right),
\\
p_{\theta}^{L+2}
&=\operatorname{softmax}\!\left(
\operatorname{LMHead}\!\left(\operatorname{OutputBlock}(H_{L+2})\right)
\right),
\end{aligned}
\end{equation}
where $p_{\theta}^{L+1}$ and $p_{\theta}^{L+2}$ denote the token predictive distributions with different loop iterations, respectively.  Given a target sequence \(y_{1:T}\), we apply token-level autoregressive cross-entropy supervision to both iterations’ outputs, yielding \(\mathcal{L}_{\mathrm{AR}}^{L+1}\) and \(\mathcal{L}_{\mathrm{AR}}^{L+2}\).
Direct supervision at each iteration optimizes its representations for prediction, while improvements to intermediate representations also enhance the quality of subsequent ones. Intermediate representations can support direct generation or serve as inputs to subsequent loops for further refinement, laying the groundwork for token-level early exit.
To further encourage subsequent iterations to improve overall affective prediction quality, we compute a weighted mean cross-entropy over valid tokens per sample at both iterations and formulate an emotion-focused sample-level monotonicity loss $\mathcal{L}_{\mathrm{M}}$:
\begin{equation}
\small
\begin{aligned}
\mathcal{L}_{\mathrm{M}}
=&\frac{1}{B}\sum_{i=1}^{B}
\operatorname{ReLU}\!\Biggl(
-\frac{1}{W_i}\sum_{t=1}^{T_i}w_{i,t}m_{i,t}
\log p_{\theta}^{L+2}\!\left(
y_{i,t}\mid y_{i,<t},x_i,v_i
\right)\\
&+\operatorname{sg}\!\left[
\frac{1}{W_i}\sum_{t=1}^{T_i}w_{i,t}m_{i,t}
\log p_{\theta}^{L+1}\!\left(
y_{i,t}\mid y_{i,<t},x_i,v_i
\right)
\right]
\Biggr),
\end{aligned}
\end{equation}
where $B$ is the batch size, and $T_i$ is the target sequence length of the $i$-th sample. The token weight $w_{i,t}$ is set to $2$ for emotion label tokens and $1$ for the remaining tokens, guiding emotion-focused iterative refinement while improving sample-level prediction quality across loop iterations. $m_{i,t}\in\{0,1\}$ is the supervision mask, and $W_i=\sum_{t=1}^{T_i}w_{i,t}m_{i,t}$ normalizes the weighted cross-entropy over valid tokens. The stop-gradient operator $\operatorname{sg}(\cdot)$ detaches the first-iteration weighted cross-entropy as a fixed reference, preventing the loss from being reduced by increasing first-iteration errors.

Individual tokens require different reasoning depths: some have sufficient representations after the first iteration, whereas others need further refinement. Requiring cross-entropy to decrease for every token across iterations would impose an overly restrictive optimization constraint. We therefore adopt a sample-level objective that measures the benefit of looped computation through sample’s weighted mean cross-entropy. This allows individual token errors to fluctuate while encouraging monotonic improvement in overall affective prediction quality and preserving flexibility for representation adjustments. $\mathcal{L}_{\mathrm{M}}$ penalizes only samples whose weighted mean cross-entropy increases in the second iteration, guiding improvements in prediction quality across iterations at the sample level. The overall post-training loss is defined as follows:
\begin{equation}
\mathcal{L}_{\mathrm{all}}=
\mathcal{L}_{\mathrm{AR}}^{L+2}
+\lambda_{L+1}\mathcal{L}_{\mathrm{AR}}^{L+1}
+\lambda_{\mathrm{M}}\mathcal{L}_{\mathrm{M}},
\end{equation}
where $\mathcal{L}_{\mathrm{AR}}^{L+1}$ and $\mathcal{L}_{\mathrm{AR}}^{L+2}$ denote the autoregressive losses over valid target tokens for the two iterations, respectively. By default, $\lambda_{L+1}$ is set to $0.1$ to maintain the first iteration’s direct prediction capability, and $\lambda_{\mathrm{M}}=1.0$. By combining autoregressive supervision at each iteration with a sample-level monotonicity constraint, post-training further optimizes reasoning within the looped architecture, enabling intermediate iterations to generate directly while guiding subsequent iterations toward effective refinement. This stage yields EmoLoop.

\begin{algorithm}[t]
\caption{Token-Level Early Exit at Inference}
\label{alg:token_early_exit}
\begin{algorithmic}[1]
\Require Current decoder state $H_r$, state index $r$,
    sample index $i$, prediction position $t$,
    final state index $r_{\max}$
\Ensure Next-token logits $z_{i,t}$

\Statex \textit{Notation:}
\Statex $H_r$: decoder hidden states after the current iteration.
\Statex $h_{i,t}^{r}$: hidden state aligned with target token $t$ for sample $i$.
\Statex $q_{i,t}^{r}$: early-exit probability;
    $\hat c_{i,t}^{\,r}$: predicted binary exit label.
\Statex $F_{\theta}^{\mathrm{dec}}$: shared loop block;
    $A_{\mathrm{dec}}$: loop adapter.
\Statex $C_{r+1}^{\mathrm{dec}}$: context for the transition from $H_r$ to $G_{r+1}$.
\Statex $G_{r+1}$: next-iteration states before selective gate fusion.
\Statex $r_{\max}$: final permitted state index; $\mathbb{I}[\cdot]$: indicator function.

\Loop
    \If{$r=r_{\max}$}
        \State $z_{i,t} \gets
            [\operatorname{LMHead}
            (\operatorname{OutputBlock}(H_r))]_{i,t}$
        \State \Return $z_{i,t}$
    \EndIf
    \State Extract $h_{i,t}^{r}$ from $H_r$ at the prediction position
    \State $q_{i,t}^{r} \gets
        \operatorname{Confidence\,Head}(h_{i,t}^{r})$
    \State $\hat c_{i,t}^{\,r} \gets
        \mathbb{I}[q_{i,t}^{r}>1-q_{i,t}^{r}]$
    \Comment{$1$: exit; $0$: continue}
    \If{$\hat c_{i,t}^{\,r}=1$}
        \State $z_{i,t} \gets
            [\operatorname{LMHead}
            (\operatorname{OutputBlock}(H_r))]_{i,t}$
        \State \Return $z_{i,t}$
    \Else
        \State $G_{r+1} \gets F_{\theta}^{\mathrm{dec}}
            (A_{\mathrm{dec}}(H_r,C_{r+1}^{\mathrm{dec}}))$
        \State $H_{r+1} \gets
            \operatorname{SelectiveGate}(H_r,G_{r+1})$
        \State $r \gets r+1$
    \EndIf
\EndLoop
\end{algorithmic}
\end{algorithm}

\vspace{-0.9em}
\subsection{Token-level Early-exit Mechanism}
\label{sec:3.d}
Tokens differ in the depth of reasoning iterations, and a fixed iteration budget incurs redundant processing for tokens whose representations are already sufficient for prediction. We therefore introduce a token-level early-exit mechanism with a lightweight confidence head that assesses whether the current representation is sufficient for prediction, enabling on-demand allocation of iterative computation.
Specifically, the confidence head consists of layer normalization, a multilayer perceptron, and a binary classification output layer. It takes the token hidden state from the current iteration as input and predicts the probability of early exit:
\begin{equation}
\small
q_{i,t}^{r} =
\operatorname{sigmoid}\!\left(
W_{\mathrm{conf}}
f_{\mathrm{conf}}\!\left(
\operatorname{LN}(h_{i,t}^{r})
\right)\!+\!b_{\mathrm{conf}}
\right),
r < r_{\max}.
\end{equation}
Here, \(h_{i,t}^{r}\) denotes the hidden state used to predict the target token \(y_{i,t}\) for the \(i\)-th sample in the \(r\)-th iteration, and \(q_{i,t}^{r}\in(0,1)\) is the corresponding early-exit probability. By default, early exit is enabled only after the first iteration. When extended to multiple iterations, the same confidence head parameters are shared across iterations.
We train the confidence head on a subset of samples drawn from EmoAnalysis while keeping the post-trained EmoLoop frozen. 
To construct early-exit supervision, we pass the current loop block hidden states \(H_r\) through the shared Output Block and language modeling head to obtain prediction logits at each position:
\begin{equation}
\begin{aligned}
\small
& z_{i,t}^{r}
=
\left[
\operatorname{LMHead}\!\left(
\operatorname{OutputBlock}(H_{r})
\right)
\right]_{i,t},\\
p_{\theta}^{r}&\left(
\cdot\mid y_{i\,<t},x_i,v_i;\,T_{\mathrm{temp}}
\right)
=
\operatorname{softmax}\!\left(
\frac{z_{i,t}^{r}}{T_{\mathrm{temp}}}
\right).
\end{aligned}
\end{equation}
Here, \(T_{\mathrm{temp}}>1\) is the temperature parameter, and \(x_i\) and \(v_i\) denote the text prompt and visual input, respectively. The hidden states and logits are aligned with the target tokens using the standard next-token shift. Temperature scaling softens the predictive distribution, allowing the supervision signal to reflect the relative competition between the target token and other candidates. Let \(e_{y_{i,t}}\) denote the one-hot distribution corresponding to the target token. We measure prediction error using the KL divergence between it and the current predictive distribution, and construct binary early-exit labels accordingly:
\begin{equation}
\begin{aligned}
d_{i,t}^{r}
&=
D_{\mathrm{KL}}\!\left(
e_{y_{i,t}}
\,\middle\|\,
p_{\theta}^{r}\!\left(
\cdot\mid y_{i,<t},x_i,v_i;\,T_{\mathrm{temp}}
\right)
\right)\\
&=
-\log p_{\theta}^{r}\!\left(
y_{i,t}\mid y_{i,<t},x_i,v_i;\,T_{\mathrm{temp}}
\right),\\
c_{i,t}^{r}
&=
\mathbb{I}\!\left[
d_{i,t}^{r}\le\tau_{\mathrm{err}}
\right],
\end{aligned}
\end{equation}
where \(\tau_{\mathrm{err}}\) is the error threshold for constructing early-exit labels, and \(\mathbb{I}[\cdot]\) denotes the indicator function. A position is labeled for early exit if $d_{i,t}^{r}$ does not exceed the threshold $\tau_{\mathrm{err}}$; otherwise, it is labeled for continued iteration. Using these labels, we train the confidence head with binary cross-entropy over all valid target positions:
\begin{equation}
\begin{aligned}
\small
\mathcal{L}_{\mathrm{conf}}
=
-\frac{1}{\sum_{i=1}^{B}M_i}
&\sum_{i=1}^{B}\sum_{t=1}^{T_i}m_{i,t}
\Bigl[
c_{i,t}^{r}\log q_{i,t}^{r}\\
&+
\bigl(1-c_{i,t}^{r}\bigr)
\log\bigl(1-q_{i,t}^{r}\bigr)
\Bigr].
\end{aligned}
\end{equation}
where \(B\), \(T_i\), \(m_{i,t}\), and \(M_i\) denote the batch size, target sequence length, supervision mask, and number of valid target tokens, respectively. Only the confidence head parameters are updated during training. At inference, after the \(r\)-th iteration, the hidden state at the current prediction position is passed to the confidence head to determine whether to exit. If early exit is selected, the current representation proceeds directly to the Output Block and language modeling head to predict the token; otherwise, computation continues to the next iteration. Thus, early-exit decisions at inference depend solely on the current hidden state, without requiring ground-truth targets or prediction-error computation. The complete early exit process at inference is presented in Algorithm \ref{alg:token_early_exit}.

Compared with sample-level early exit, token-level decisions accommodate varying reasoning requirements across tokens, preventing a few difficult tokens from determining the computational depth of the entire sequence. The model produces early predictions for tokens with sufficiently developed representations while allocating additional iterations to those requiring further refinement, reducing redundant computation and enabling finer-grained, on-demand reasoning. During inference, missing second-iteration KV states are substituted with their first-iteration counterparts (see \textbf{Appendix B}).

\begin{table*}[t]
\centering
\vspace{-0.9em}
\caption{Performance comparison of different models on the EmoAnalysis test set for expression-level emotional understanding. The evaluation focuses on subject-level affective cues, including facial expressions, body postures, gestures, and observable behaviors. The best results are highlighted in \textbf{bold}.}
\vspace{-0.2em}
\label{tab:understanding_expression}
\setlength{\tabcolsep}{3.5pt}
\renewcommand{\arraystretch}{1.08}
\resizebox{\textwidth}{!}{
\begin{tabular}{lccccccccc}
\toprule
\textbf{Method} & \textbf{BLEU-1} & \textbf{BLEU-2} & \textbf{BLEU-3} & \textbf{BLEU-4} & \textbf{ROUGE-1} & \textbf{ROUGE-2} & \textbf{ROUGE-L} & \textbf{METEOR} & \textbf{SBS} \\
\midrule
Qwen-3.8-Max~\cite{team2026qwen3}        & 52.77 & 44.45 & 35.92 & 29.62 & 34.46 & 8.11 & 24.74 & 20.89 & 66.20 \\
Intern-S2~\cite{bai2026intern}           & 58.66 & 49.50 & 39.87 & 32.59 & 35.59 & 9.25 & 25.48 & 22.79 & 67.49 \\
Kimi-k3.1-Pro~\cite{team2026kimi}        & 28.89 & 22.99 & 17.67 & 13.95 & 30.16 & 5.27 & 20.74 & 13.48 & 60.16 \\
DeepSeek-v4.1-flash~\cite{xu2026deepseek}     & 35.62 & 28.73 & 22.08 & 17.32 & 30.60 & 6.49 & 21.73 & 14.77 & 59.72 \\
GLM-5.3-flashx~\cite{zhipu2026glm}       & 48.25 & 39.93 & 31.35 & 25.05 & 31.76 & 7.61 & 22.69 & 18.81 & 59.50 \\
Sensenova-6.8-flash     & 50.79 & 42.48 & 33.85 & 27.54 & 33.85 & 10.24 & 25.28 & 20.79 & 60.80 \\
MiMo-v2.6-Pro~\cite{qiao2026mimo}        & 47.73 & 38.56 & 29.41 & 22.94 & 30.46 & 6.74 & 22.37 & 16.21 & 58.71 \\
MiniMax-M3.1-Flash~\cite{lai2026minimax}         & 18.97 & 14.58 & 10.51 & 7.72 & 24.77 & 3.70 & 17.17 & 9.42 & 54.77 \\
\midrule
Qwen3.8-27B~\cite{team2026qwen3}         & 56.54 & 48.44 & 40.00 & 33.55 & 38.49 & 10.65 & 27.26 & 24.80 & 69.75 \\
Qwen3.5-27B~\cite{team2026qwen3_5}       & 60.85 & 51.60 & 41.99 & 34.74 & 36.51 & 9.63 & 25.69 & 24.26 & 69.35 \\
EmoViT~\cite{xie2024emovit}              & 52.18 & 43.17 & 33.78 & 26.95 & 32.15 & 8.09 & 22.59 & 18.09 & 58.49 \\
Emosym~\cite{zhu2025emosym}              & 82.03 & 75.25 & 68.34 & 62.80 & 61.13 & 37.52 & 49.04 & 54.12 & 84.56 \\
Uni-EmoAgent~\cite{wang2026uni} & 82.18 & 75.20 & 68.05 & 62.36 & 61.46 & 37.23 & 49.73 & 55.22 & 85.05 \\
\midrule
Qwen3-VL-2B-Instruct (Trained) & 83.26 & 77.09 & 70.65 & 64.52 & 64.31 & 41.13 & 52.64 & 57.63 & 86.97 \\
\rowcolor{yellow!15}
\textbf{EmoLoop (Ours)}        & \textbf{84.49} & \textbf{78.23} & \textbf{71.87} & \textbf{66.84} & \textbf{66.15} & \textbf{43.14} & \textbf{54.75} & \textbf{59.20} & \textbf{88.48} \\
\bottomrule
\end{tabular}
}
\vspace{-0.5em}
\end{table*}

\begin{table*}[t]
\centering
\vspace{-0.2em}
\caption{Performance comparison of different models on the EmoAnalysis test set for background-level emotional understanding, which focuses on the generated background descriptions. The best results are highlighted in \textbf{bold}.}
\vspace{-0.2em}
\label{tab:understanding_background}
\setlength{\tabcolsep}{3.5pt}
\renewcommand{\arraystretch}{1.08}
\resizebox{\textwidth}{!}{
\begin{tabular}{lccccccccc}
\toprule
\textbf{Method} & \textbf{BLEU-1} & \textbf{BLEU-2} & \textbf{BLEU-3} & \textbf{BLEU-4} & \textbf{ROUGE-1} & \textbf{ROUGE-2} & \textbf{ROUGE-L} & \textbf{METEOR} & \textbf{SBS} \\
\midrule
Qwen-3.8-Max~\cite{team2026qwen3}        & 46.56 & 41.15 & 34.99 & 30.21 & 43.67 & 14.23 & 31.56 & 25.08 & 76.87 \\
Intern-S2~\cite{bai2026intern}           & 48.09 & 42.11 & 35.23 & 29.91 & 41.10 & 12.27 & 28.87 & 23.61 & 74.15 \\
Kimi-k3.1-Pro~\cite{team2026kimi}        & 10.86 & 9.59 & 7.95 & 6.67 & 30.03 & 6.57 & 19.57 & 12.98 & 69.00 \\
DeepSeek-v4.1-flash~\cite{xu2026deepseek}     & 20.38 & 17.99 & 15.12 & 12.86 & 33.75 & 8.00 & 22.34 & 15.45 & 67.95 \\
GLM-5.3-flashx~\cite{zhipu2026glm}       & 43.50 & 38.30 & 32.27 & 27.60 & 40.83 & 12.52 & 28.61 & 23.47 & 72.99 \\
Sensenova-6.8-flash     & 50.55 & 44.66 & 38.18 & 33.11 & 44.20 & 16.06 & 32.10 & 27.32 & 73.35 \\
MiMo-v2.6-Pro~\cite{qiao2026mimo}        & 35.75 & 31.55 & 26.57 & 22.65 & 37.90 & 9.99 & 26.33 & 19.17 & 72.17 \\
MiniMax-M3.1-Flash~\cite{lai2026minimax}      & 5.09 & 4.54 & 3.78 & 3.18 & 25.51 & 4.38 & 16.38 & 10.08 & 67.97 \\
\midrule
Qwen3.8-27B~\cite{team2026qwen3}         & 39.10 & 34.69 & 29.62 & 25.63 & 43.56 & 15.71 & 31.52 & 24.28 & 74.16 \\
Qwen3.5-27B~\cite{team2026qwen3_5}       & 57.77 & 50.87 & 43.33 & 37.50 & 45.92 & 16.87 & 33.47 & 28.71 & 76.34 \\
EmoViT~\cite{xie2024emovit}              & 54.56 & 48.20 & 41.21 & 35.71 & 44.17 & 15.88 & 31.88 & 27.96 & 75.59 \\
Emosym~\cite{zhu2025emosym}              & 80.43 & 72.39 & 64.30 & 57.96 & 55.39 & 27.68 & 42.30 & 45.03 & 84.65 \\
Uni-EmoAgent~\cite{wang2026uni} & 80.74 & 72.51 & 64.10 & 57.49 & 55.01 & 27.89 & 42.65 & 45.41 & 85.02 \\
\midrule
Qwen3-VL-2B-Instruct (Trained) & 82.31 & 74.65 & 67.53 & 61.43 & 60.34 & 35.31 & 47.89 & 51.23 & 87.23 \\
\rowcolor{yellow!15}
\textbf{EmoLoop (Ours)}                 & \textbf{83.56} & \textbf{76.15} & \textbf{68.97} & \textbf{63.46} & \textbf{62.56} & \textbf{37.62} & \textbf{50.67} & \textbf{53.86} & \textbf{88.45} \\
\bottomrule
\end{tabular}
}
\vspace{-1.2em}
\end{table*}

\section{Experiments}

\subsection{Datasets and Implementation Details}
For pretraining, we adopt the EMOVA-alignment~\cite{chen2025emova} dataset after removing its speech data, leaving primarily images paired with detailed captions. We randomly partition the remaining data into two disjoint subsets comprising \(1/4\) and \(3/4\) of the samples, respectively, for continual pretraining of the looped decoder and joint pretraining of the whole model, to establish semantic alignment between visual objects and textual concepts. For post-training, we employ EmoAnalysis, a dataset designed for fine-grained emotion recognition and explanatory reasoning. It covers $20$ emotion categories, with each sample comprising an image, an emotion label, and a structured explanation. The model is trained to identify the emotion conveyed by an image and describe supporting visual evidence, including the subject’s facial expression and the background, thereby developing both emotion recognition and emotion-related reasoning capabilities.

For emotion understanding, we report BLEU-1--4, ROUGE-1/2/L, METEOR, and Sentence-BERT cosine similarity between embeddings (SBS), evaluated separately on expression descriptions, background descriptions, and complete responses. For emotion recognition, we report accuracy, precision, recall, and macro-averaged F1 to comprehensively assess reasoning quality and multiclass classification performance.

We adopt Qwen3-VL-2B-Instruct as the backbone, with encoder layers $14-22$ and decoder layers $3-26$ selected for looping. The default number of iterations is two. The loop adapter uses $256$-dimensional attention representations with $8$ cross-attention heads. The weights and biases of the selective gate’s output layer are initialized to zero, yielding an initial gating value of $0.5$ after sigmoid activation. Both pretraining and post-training use a batch size of $8$ and a learning rate of \(1\times10^{-5}\), with a weight decay of $0.01$ and a warmup ratio of $0.03$. For the confidence head, supervision labels are derived from the negative log-likelihood of the ground-truth token at a temperature of $2.0$. The error threshold for assigning early-exit labels is set to $0.6341$, the median obtained through calibration on the training set. The confidence head is trained for $3$ epochs with a learning rate of \(3\times10^{-4}\). During inference, we employ greedy decoding and make early-exit decisions for each token.

\begin{table*}[t]
\centering
\vspace{-0.9em}
\caption{Overall performance comparison of different models on the EmoAnalysis test set for structured emotional understanding. The overall evaluation considers the quality of complete generated explanations, including category descriptions, background cues, expression cues, and logic reasoning. The best results are highlighted in \textbf{bold}.}
\vspace{-0.2em}
\label{tab:understanding_overall}
\setlength{\tabcolsep}{3.5pt}
\renewcommand{\arraystretch}{1.08}
\resizebox{\textwidth}{!}{
\begin{tabular}{lccccccccc}
\toprule
\textbf{Method} & \textbf{BLEU-1} & \textbf{BLEU-2} & \textbf{BLEU-3} & \textbf{BLEU-4} & \textbf{ROUGE-1} & \textbf{ROUGE-2} & \textbf{ROUGE-L} & \textbf{METEOR} & \textbf{SBS} \\
\midrule
Qwen-3.8-Max~\cite{team2026qwen3}        & 64.80 & 59.71 & 52.03 & 45.06 & 43.87 & 15.80 & 30.52 & 27.03 & 78.61 \\
Intern-S2~\cite{bai2026intern}           & 75.85 & 68.94 & 59.42 & 50.84 & 42.84 & 15.95 & 29.21 & 27.93 & 79.58 \\
Kimi-k3.1-Pro~\cite{team2026kimi}        & 23.65 & 22.36 & 19.75 & 17.19 & 38.27 & 11.13 & 24.89 & 16.45 & 74.47 \\
DeepSeek-v4.1-flash~\cite{xu2026deepseek}     & 34.58 & 32.28 & 28.36 & 24.62 & 38.71 & 12.38 & 25.79 & 18.98 & 73.41 \\
GLM-5.3-flashx~\cite{zhipu2026glm}       & 64.71 & 59.15 & 51.23 & 44.10 & 41.56 & 16.43 & 29.17 & 25.69 & 75.70 \\
Sensenova-6.8-flash     & 66.57 & 61.10 & 53.47 & 46.64 & 43.97 & 18.23 & 31.06 & 28.54 & 75.72 \\
MiMo-v2.6-Pro~\cite{qiao2026mimo}        & 55.45 & 50.87 & 44.02 & 37.84 & 40.01 & 13.70 & 28.05 & 22.68 & 75.16 \\
MiniMax-M3.1-Flash~\cite{lai2026minimax}      & 14.64 & 13.82 & 12.23 & 10.67 & 34.00 & 10.24 & 22.74 & 14.30 & 73.86 \\
\midrule
Qwen3.8-27B~\cite{team2026qwen3}         & 65.60 & 60.44 & 52.79 & 45.83 & 45.35 & 17.01 & 30.46 & 28.19 & 79.08 \\
Qwen3.5-27B~\cite{team2026qwen3_5}       & 77.09 & 70.36 & 61.18 & 52.92 & 45.43 & 18.12 & 30.74 & 30.09 & 80.11 \\
EmoViT~\cite{xie2024emovit}           & 72.60 & 66.23 & 57.77 & 50.28 & 44.28 & 18.79 & 30.44 & 29.22 & 80.01 \\
Emosym~\cite{zhu2025emosym}              & 85.61 & 79.52 & 72.41 & 65.71 & 57.51 & 31.44 & 43.33 & 45.90 & 84.77 \\
Uni-EmoAgent~\cite{wang2026uni} & 86.44 & 80.22 & 72.35 & 65.40 & 57.41 & 31.95 & 43.75 & 46.24 & 85.35 \\
\midrule
Qwen3-VL-2B-Instruct (Trained) & 87.10 & 81.47 & 74.20 & 67.80 & 61.08 & 37.16 & 48.07 & 49.15 & 86.08 \\
\rowcolor{yellow!15}
\textbf{EmoLoop (Ours)}                  & \textbf{87.95} & \textbf{82.11} & \textbf{75.34} & \textbf{69.11} & \textbf{62.88} & \textbf{38.59} & \textbf{49.56} & \textbf{50.91} & \textbf{86.81} \\
\bottomrule
\end{tabular}
}
\vspace{-0.7em}
\end{table*}

\begin{table}[t]
\centering
\small
\vspace{-0.9em}
\caption{Emotion recognition performance of models on the EmoAnalysis test set. The best results are highlighted in \textbf{bold}. Acc., Pre., Rec., and F1 denote accuracy, precision, recall, and macro-averaged F1, respectively.}
\vspace{-0.2em}
\label{tab:emotion_recognition}
\setlength{\tabcolsep}{4.5pt}
\renewcommand{\arraystretch}{1.08}
\resizebox{1\columnwidth}{!}{
\begin{tabular}{lcccc}
\toprule
\textbf{Method} & \textbf{Acc.} & \textbf{Pre.} & \textbf{Rec.} & \textbf{F1} \\
\midrule
Qwen-3.8-Max~\cite{team2026qwen3}           & 41.87 & 38.55 & 48.05 & 34.84 \\
Intern-S2~\cite{bai2026intern}                 & 39.48 & 38.71 & 41.86 & 28.80 \\
Kimi-k3.1-Pro~\cite{team2026kimi} & 42.30 & 37.49 & 42.21 & 34.01 \\
DeepSeek-v4.1-flash~\cite{xu2026deepseek}              & 39.91 & 34.57 & 36.59 & 29.05 \\
GLM-5.3-flashx~\cite{zhipu2026glm}      & 38.61 & 37.11 & 39.27 & 30.40 \\
Sensenova-6.8-flash           & 33.62 & 35.09 & 39.38 & 28.62 \\
MiMo-v2.6-Pro~\cite{qiao2026mimo}            & 35.36 & 34.86 & 44.48 & 29.43 \\
MiniMax-M3.1-Flash~\cite{lai2026minimax}     & 37.74 & 35.79 & 41.73 & 29.38 \\
\midrule
Qwen3.8-27B~\cite{team2026qwen3}             & 37.74 & 42.15 & 47.11 & 32.39 \\
Qwen3.5-27B~\cite{team2026qwen3_5}             & 39.70 & 41.02 & 49.28 & 33.43 \\
EmoViT~\cite{xie2024emovit}            & 49.24 & 38.16 & 34.26 & 30.31 \\
Emosym~\cite{zhu2025emosym}              & 66.87 & 53.67 & 44.34 & 44.58 \\
Uni-EmoAgent~\cite{wang2026uni}   & 65.51 & 52.79 & 45.64 & 46.89 \\
\midrule
\begin{tabular}[c]{@{}l@{}}
Qwen3-VL-2B-Instruct\\
\footnotesize~~~~~~~~~ (Trained)
\end{tabular}                     & 66.70 & 50.85 & 45.94 & 46.61 \\
\rowcolor{yellow!15}
\textbf{EmoLoop (Ours)}           & \textbf{69.90} & \textbf{56.91} & \textbf{49.75} & \textbf{50.79} \\
\bottomrule
\end{tabular}
}
\vspace{-0.8em}
\end{table}

\vspace{-0.3em}
\subsection{Comparative Experiment}
\vspace{-0.2em}

We compare EmoLoop with existing methods in terms of emotional reasoning quality and emotion recognition performance, with results reported in TABLEs~\ref{tab:understanding_expression}, \ref{tab:understanding_background}, \ref{tab:understanding_overall} and TABLE~\ref{tab:emotion_recognition}, respectively. The comparison includes mainstream general-purpose multimodal large language models and specialized emotion models, along with Qwen3-VL-2B-Instruct trained on identical data as a baseline to isolate the gains from the looped architecture.
For emotional reasoning quality, EmoLoop achieves the best results across all evaluation metrics for expression descriptions, background descriptions, and overall responses. Compared with the baseline, EmoLoop yields substantial BLEU-4 gains across all three evaluation dimensions, indicating improved phrasing over contiguous text spans. Consistent improvements in SBS further suggest closer semantic alignment between the generated explanations and the reference emotion analyses. For emotion recognition, EmoLoop outperforms all comparison methods in accuracy, precision, recall, and macro-averaged F1, demonstrating advantages in both overall prediction accuracy and balanced recognition across emotion categories.

Notably, although the trained Qwen3-VL-2B-Instruct outperforms Uni-EmoAgent across all emotional understanding metrics, its recognition accuracy improves only modestly, while its macro-averaged F1 slightly declines. This suggests that closer agreement between generated explanations and reference texts does not necessarily translate into more accurate and balanced emotion recognition; the gains may instead primarily reflect adaptation to expression styles and descriptive patterns. In contrast, EmoLoop improves both reasoning quality and recognition accuracy, supporting the effectiveness of iterative refinement through finer-grained perception of emotional cues and deeper semantic integration.

\vspace{-0.5em}
\subsection{In-depth Analysis of Training Strategies}

To evaluate the effectiveness of pretraining, we conduct experiments on multiple multimodal benchmarks covering general visual question answering, text recognition, chart understanding, and hallucination detection, as reported in TABLE~\ref{tab:general_results}. Specifically, we remove the speech data from EMOVA-sft~\cite{chen2025emova} and randomly select $40000$ samples for fine-tuning. Compared with pretraining, this fine-tuning stage uses substantially less data and primarily serves to activate existing knowledge and adapt instruction-following and response patterns, allowing us to assess how the capabilities acquired during pretraining translate to downstream tasks.
Our model outperforms Qwen3-VL-2B-Instruct on multiple benchmarks and achieves the highest average score over other models, demonstrating that the benefits of the looped architecture extend to general multimodal tasks. These findings support the effectiveness of our pretraining strategy in adapting the model to repeated execution of shared layers and improving task performance through iterative representation refinement.

\begin{table*}[t]
\centering
\caption{Comparison with existing methods on general multimodal benchmarks. Results marked with $^\dagger$ are cited from HIVE~\protect\cite{hive}.}
\label{tab:general_results}
\resizebox{\textwidth}{!}{
\begin{tabular}{lcccccccccc}
\toprule
\multirow{2}{*}{Method} 
& \multirow{2}{*}{Backbone} & \multicolumn{4}{c}{General VQA} & \multicolumn{3}{c}{OCR \& Chart} & \multicolumn{1}{c}{Others} &  \multirow{2}{*}{Avg.} \\
\cmidrule(lr){3-6} \cmidrule(lr){7-9} \cmidrule(lr){10-10} & 
& MMB & SQA$_{\mathrm{img}}$ & SEED$_{\mathrm{img}}$ & RWQA & TVQA$_{\mathrm{val}}$ & CQA$_{\mathrm{test}}$ & DVQA$_{\mathrm{val}}$ & POPE \\
\midrule
Gemma3-4B-PT$^\dagger$ & Dense & - & - & - & 45.5 & 58.9 & 63.6 & 72.8 & - & - \\
MobileVLM V2 7B$^\dagger$ & Dense & 69.2 & 74.8 & - & - & 62.3 & - & - & 85.3 & - \\
Bunny-v1.1-4B$^\dagger$ & Dense & 74.2 & 78.3 & 72.5 & - & - & - & - & 87.2  & -\\
Imp-4B$^\dagger$ & Dense & 73.3 & 78.3 & - & - & 60.2 & - & - & 86.9 & - \\
VITA-7B$^\dagger$ & Dense & 71.8 & - & 72.6 & 59.0 & 71.8 & 76.6 & - & 86.4 & - \\
Emu3-8B$^\dagger$ & Dense & 58.5 & 89.2 & 68.2 & 57.4 & 64.7 & 68.6 & 76.3 & 85.2 & 71.0 \\
HIVE-4B$^\dagger$ & Looped & 69.6 & \textbf{91.6} & 70.5 & 57.9 & 57.5 & 67.0 & 73.2 & 87.6 & 71.9 \\
\midrule
Qwen3-VL-2B-Instruct & Dense & 75.5 & 87.7 & \textbf{75.7} & 62.7 & 79.1 & \textbf{78.8} & 91.6 & 87.1 & 79.8 \\
Ours (w/o $2$nd training stage) & Looped & 77.6 & 87.9 & 75.4 & 63.9 & 79.4 & 78.6 & 91.9 & 88.0 & 80.3 \\
Ours (w/o MMD) & Looped & 79.1 & 88.0 & 75.3 & 64.8 & \textbf{79.8} & 78.5 & 92.0 & 88.3 & 80.7 \\
\rowcolor{yellow!15}
Ours & Looped & \textbf{80.1} & 88.2 & 75.5 & \textbf{65.1} & \textbf{79.8} & 78.5 & \textbf{92.1} & \textbf{88.8} & \textbf{81.0} \\
\bottomrule
\end{tabular}
}
\vspace{-1em}
\end{table*}

To further examine the role of two-stage pretraining, we construct an ablation variant that omits the second training stage, denoted as Ours (w/o 2nd training stage). This variant still outperforms the baseline, supporting the effectiveness of the first pretraining stage. However, it underperforms the full training strategy on most benchmarks, indicating that adapting the decoder alone is insufficient to fully realize the potential of the looped architecture. Joint pretraining of the encoder and decoder helps coordinate visual representations with language reasoning, enabling the two components to adapt to each other within the iterative computation.
Moreover, we remove the MMD regularizer while retaining the second stage of joint pretraining, yielding Ours (w/o MMD). This variant achieves lower performance than the model trained with the full strategy, suggesting that MMD helps preserve existing visual knowledge by constraining excessive representation drift as the model adapts to looped computation.

\begin{figure}[!t]
\centering
\includegraphics[width=1\linewidth]{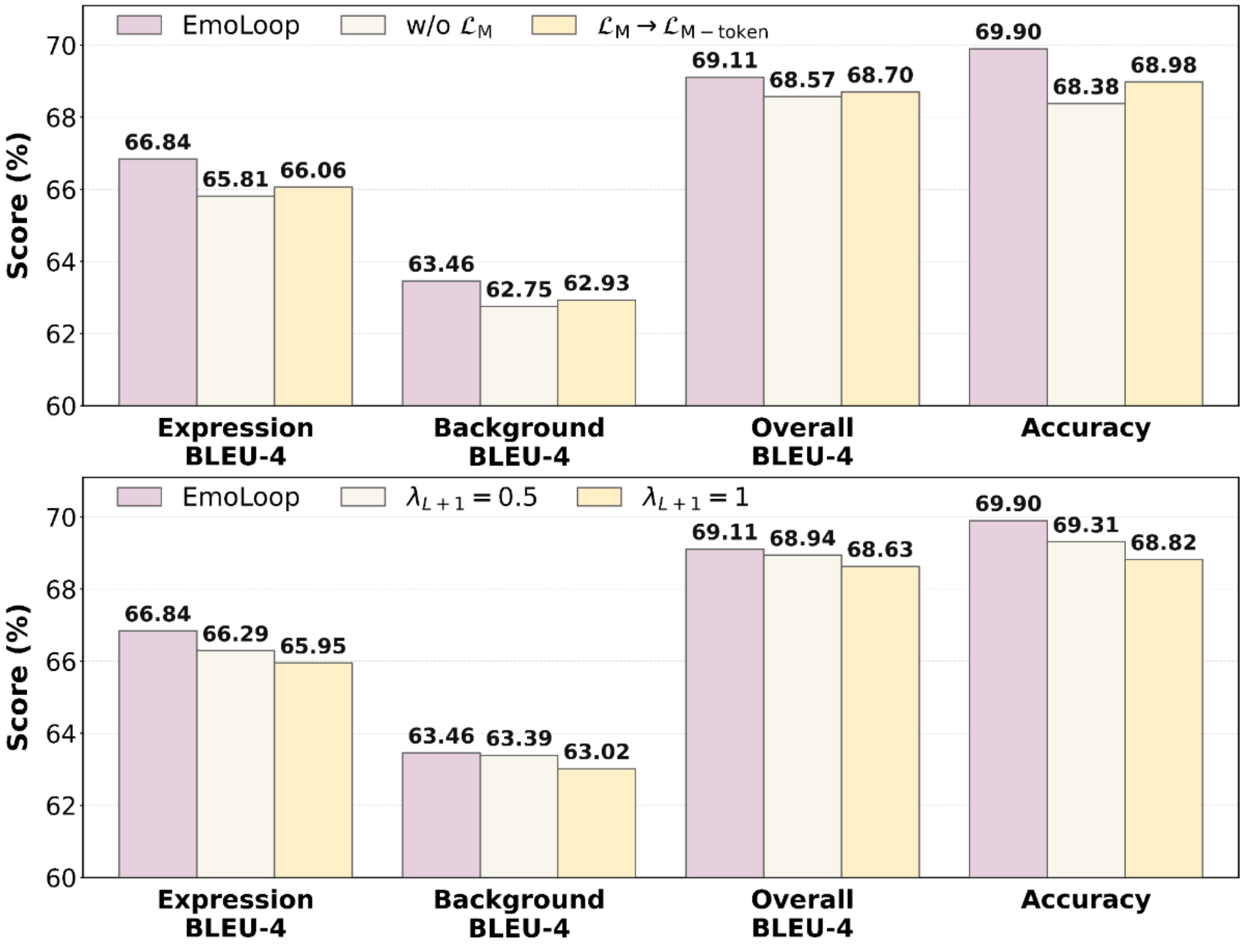}
\vspace{-2em}
\caption{Comparison of different settings during the post-training process.}
\vspace{-1.em}
\label{fig:train_ablation}
\end{figure}

To examine the effects of different loss configurations during post-training, we conduct ablation experiments on the granularity of the monotonicity constraint and the weight of first-iteration autoregressive supervision, evaluating expression, background, and overall BLEU-4 together with recognition accuracy (Fig.~\ref{fig:train_ablation}). In the upper panel, removing the monotonicity loss (w/o \(\mathcal{L}_{\mathrm{M}}\)) produces the largest decline across all metrics. Although a token-level constraint (\(\mathcal{L}_{\mathrm{M}}\rightarrow\mathcal{L}_{\mathrm{M-token}}\)) improves upon this variant, it remains less effective than the sample-level objective. 
These results suggest that the monotonicity loss promotes effective refinement across loop iterations. Token-level constraints impose overly strict penalties on local increases in prediction error, whereas the sample-level objective allows such fluctuations while encouraging overall improvement.
The lower panel examines the effect of the first-iteration autoregressive loss weight \(\lambda_{L+1}\) using the same metrics. As \(\lambda_{L+1}\) increases, performance progressively declines across all metrics. A smaller weight better balances direct prediction capability with subsequent iterative refinement, while an excessively large weight may overemphasize first-iteration predictions during optimization, weakening collaborative refinement across iterations.

\vspace{-0.3em}
\subsection{In-depth Analysis of Module Design}

\begin{figure}[!t]
\centering
\includegraphics[width=1\linewidth]{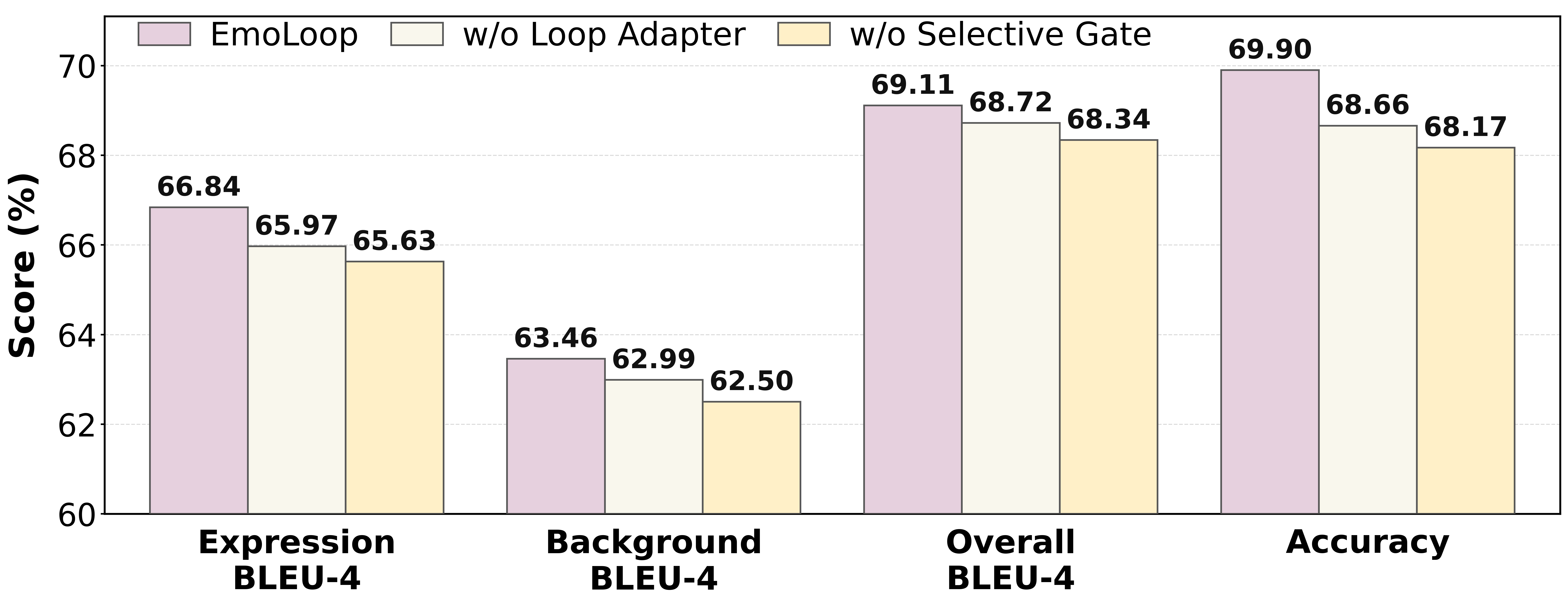}
\vspace{-2em}
\caption{Ablation study on the loop adapter and selective gate modules.}
\vspace{-0.6em}
\label{fig:module_ablation}
\end{figure}

Through ablation experiments, we assess the effects of module design and loop configurations on model performance. The loop adapter and selective gate provide iteration-specific conditioning and representation fusion, respectively. We remove each module separately to evaluate its contribution, with the results shown in Fig.~\ref{fig:module_ablation}. Here, w/o Loop Adapter denotes replacing the loop adapter with a standard loop-index embedding. Removing either module degrades performance, with a more pronounced decline when the selective gate is removed, indicating that both modules contribute to effective looped reasoning. The loop adapter injects iteration-specific conditions, enabling the shared loop block to learn distinct behaviors across iterations. The selective gate adaptively incorporates representation updates at the token and channel levels, suppressing unhelpful updates while retaining useful refinements, thereby supporting the progressive refinement of emotion representations in subsequent iterations.

For loop configurations, we first examine how the encoder and decoder iteration counts affect performance, with results shown in TABLE~\ref{tab:loop_number}. Compared with E1D1, E1D2 improves all metrics, suggesting that increasing decoder reasoning depth helps further integrate emotional evidence and refine predictions. E2D2 achieves additional gains, indicating that iterative visual encoding enhances the perception of emotion-related details and provides richer visual representations for the decoder. Further increasing the iteration counts yields only marginal gains or fluctuations across metrics, reflecting diminishing returns alongside increasing computational cost. We therefore use two iterations for both the encoder and decoder by default to balance performance and efficiency.

We further analyze the effect of loop layer ranges on performance. Since the default decoder loop range covers most intermediate layers (indices 3-26), we fix the decoder configuration and focus on the encoder loop range. To assess how different ranges affect visual understanding, we evaluate on general multimodal benchmarks, with results reported in TABLE~\ref{tab:loop_layer_ranges}. In addition to RWQA and POPE, we use COCO-2017-val and $5000$ randomly sampled examples from ShareGPT4V, using SBS to assess description quality on the latter two datasets. Here, w/o loop denotes an encoder without iterative execution, and \([a,b]\) specifies the layer range selected for looping. The third configuration applies looping separately to both ranges. The results show that looping over the later layers \([14,22]\) improves all metrics. In contrast, looping over the earlier layers \([1,13]\) degrades performance, and additionally looping over the later layers does not restore performance to the level achieved without encoder looping. These results suggest that the benefits of looping depend closely on the layer range, consistent with the analysis in Section~\ref{sec:3.b}. Earlier layers perform perception at different granularities, and repeated execution may disrupt feature construction; later layers focus on semantic understanding and are suited to representation refinement through looped computation.

\begin{table}[t]
\centering
\vspace{-0.5em}
\caption{Comparison across encoder and decoder iteration counts. E and D denote the encoder and decoder, respectively; the following numbers indicate their maximum iteration counts. E2D2 (EmoLoop) balances performance and inference cost.}
\vspace{-0.2em}
\label{tab:loop_number}
\setlength{\tabcolsep}{3.5pt}
\renewcommand{\arraystretch}{1.08}
\resizebox{1\columnwidth}{!}{
\begin{tabular}{lcccc}
\toprule
\textbf{Method}
& \begin{tabular}[c]{@{}c@{}}\textbf{Expression}\\\textbf{BLEU-4}\end{tabular}
& \begin{tabular}[c]{@{}c@{}}\textbf{Background}\\\textbf{BLEU-4}\end{tabular}
& \begin{tabular}[c]{@{}c@{}}\textbf{Overall}\\\textbf{BLEU-4}\end{tabular}
& \textbf{Acc.} \\
\midrule
E1D1 (Baseline) & 64.52 & 61.43 & 67.80 & 66.70 \\
E1D2            & 65.61 & 62.89 & 68.53 & 68.44 \\
E2D2 (EmoLoop)  & 66.84 & 63.46 & 69.11 & 69.90 \\
E2D3            & \textbf{67.07} & 63.45 & \textbf{69.19} & \textbf{70.23} \\
E3D3            & 66.88 & \textbf{63.50} & 69.14 & 70.01 \\
\bottomrule
\end{tabular}
}
\vspace{-0.6em}
\end{table}

\begin{table}[t]
\centering
\vspace{-0.1em}
\caption{Effect of encoder loop ranges on performance. \([a,b]\) denotes the range of layer indices selected for looping.}
\vspace{-0.2em}
\label{tab:loop_layer_ranges}
\setlength{\tabcolsep}{3.5pt}
\renewcommand{\arraystretch}{1.08}
\resizebox{1\columnwidth}{!}{
\begin{tabular}{lcccc}
\toprule
\textbf{Method}
& \begin{tabular}[c]{@{}c@{}}\textbf{COCO-2017}\\\textbf{SBS}\end{tabular}
& \begin{tabular}[c]{@{}c@{}}\textbf{ShareGPT4V}\\\textbf{SBS}\end{tabular}
& \textbf{RWQA}
& \textbf{POPE} \\
\midrule
w/o loop         & 59.1 & 81.7 & 64.1 & 88.3 \\
$[1,13]$         & 58.2 & 80.3 & 63.1 & 87.7 \\
$[1,13],[14,22]$ & 58.8 & 81.2 & 63.8 & 88.1 \\
$[14,22]$        & \textbf{59.7} & \textbf{82.4} & \textbf{65.1} & \textbf{88.8} \\
\bottomrule
\end{tabular}
}
\vspace{-0.6em}
\end{table}

\subsection{In-depth Analysis of Early Exit}

We further analyze the effects of early-exit settings on model performance and decoding cost. The error threshold \(\tau_{\mathrm{err}}\) determines the prediction quality required for early-exit labeling, thereby controlling the confidence head’s exit tendency. We randomly select $256$ samples from the EmoAnalysis training set for calibration and compute the negative log-probability of each valid target token after the first decoder iteration at temperature \(T=2\). Using selected quantiles of these prediction errors as thresholds, we generate early-exit labels and train a corresponding confidence head for each setting, with resulting performance and prediction depth reported in TABLE~\ref{tab:early_exit_threshold}. The rows correspond, in order, to thresholds that label all, 75\%, 50\%, and 25\% of valid target positions in the calibration set as eligible for early exit, followed by a setting that labels all positions as requiring further iteration to refine their hidden representations.

The last three settings achieve similar overall performance, but lower thresholds require more loop iterations with limited additional gains. For the first two settings, increasing the threshold reduces the average iteration count while progressively degrading performance, with a more pronounced decline in recognition performance when all tokens exit after the first iteration. To balance performance and decoding cost, we use the median calibration error, \(0.6341\), as the default threshold for early-exit labeling.

\begin{table}[t]
\centering
\vspace{-0.3em}
\caption{Effect of the early-exit labeling threshold \(\tau_{\mathrm{err}}\) on performance and average loop depth. Avg. Loop denotes the average number of decoder iterations per generated token.}
\label{tab:early_exit_threshold}
\setlength{\tabcolsep}{3.5pt}
\renewcommand{\arraystretch}{1.08}
\resizebox{1\columnwidth}{!}{
\begin{tabular}{lccccc}
\toprule
$\boldsymbol{\tau_{\mathrm{err}}}$
& \begin{tabular}[c]{@{}c@{}}
\textbf{Expression}\\
\textbf{BLEU-4}
\end{tabular}
& \begin{tabular}[c]{@{}c@{}}
\textbf{Background}\\
\textbf{BLEU-4}
\end{tabular}
& \begin{tabular}[c]{@{}c@{}}
\textbf{Overall}\\
\textbf{BLEU-4}
\end{tabular}
& \textbf{Acc.}
& \begin{tabular}[c]{@{}c@{}}
\textbf{Avg.}\\
\textbf{Loop}
\end{tabular} \\
\midrule
$+\infty$          & 65.56 & 63.06 & 68.75 & 67.84 & 1.00 \\
$1.3994$           & 65.73 & 63.10 & 68.97 & 69.74 & 1.23 \\
$0.6341$  & 66.84 & 63.46 & 69.11 & \textbf{69.90} & 1.52 \\
$0.1428$           & \textbf{67.01} & 63.47 & \textbf{69.14} & \textbf{69.90} & 1.76 \\
$0$                & 66.56 & \textbf{63.59} & 69.08 & \textbf{69.90} & 2.00 \\
\bottomrule
\end{tabular}
}
\vspace{-1em}
\end{table}

\begin{figure*}[!t]
\centering
\vspace{-0.3em}
\includegraphics[width=1\textwidth]{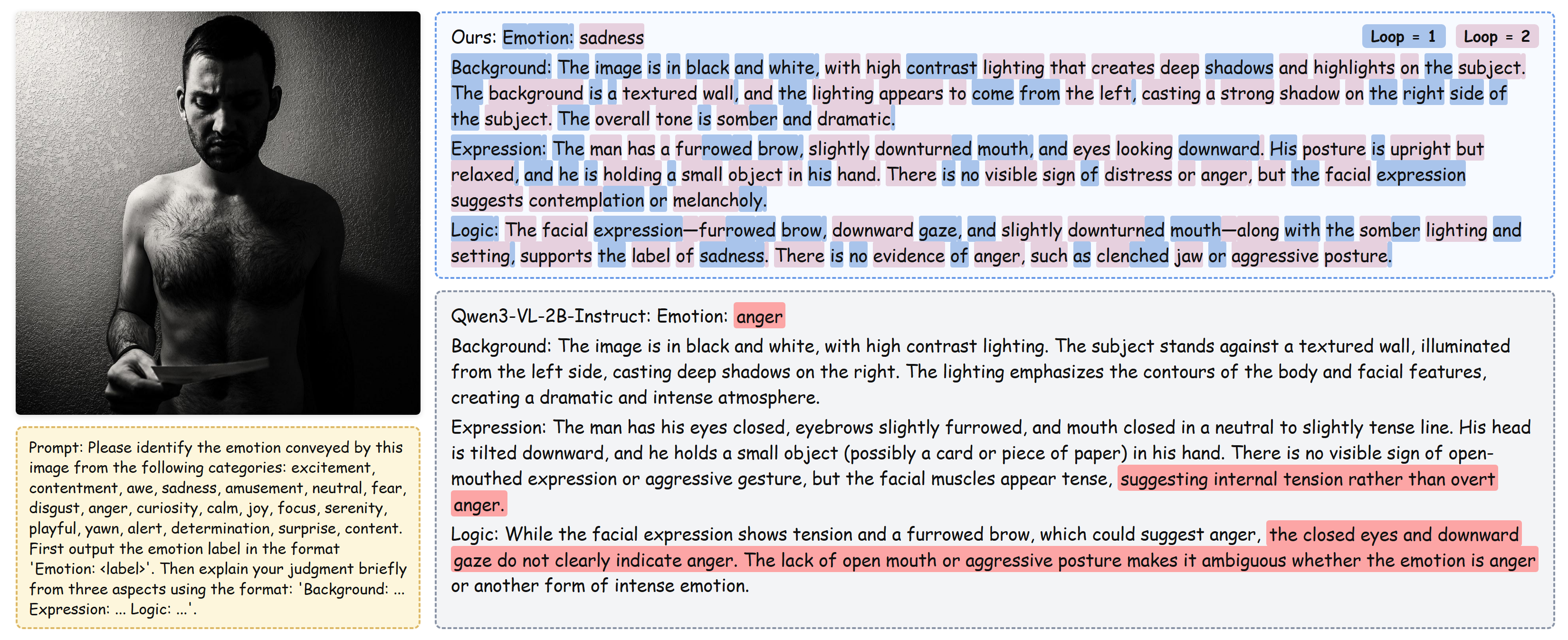}
\vspace{-1.5em}
\caption{Qualitative comparison between EmoLoop and trained Qwen3-VL-2B-Instruct (Baseline). In EmoLoop, \colorbox[HTML]{A9C4EB}{blue} and \colorbox[HTML]{E6D0DE}{purple} indicate different loop depths, while \colorbox[HTML]{EA6B66}{red} highlights errors in the baseline output.}
\vspace{-0.8em}
\label{fig:visualization}
\end{figure*}

Fig.~\ref{fig:visualization} visually compares the reasoning behavior of EmoLoop and the trained Qwen3-VL-2B-Instruct during emotion recognition and understanding, with token-level loop depths annotated for EmoLoop. The results show that EmoLoop adaptively allocates loop depth during inference: it frequently triggers early exit on formatting tokens and surface-level scene descriptions, whereas it tends to invoke deeper loops when identifying core emotion labels and capturing subtle emotional cues. By deepening its reasoning, EmoLoop integrates image details and rules out confounding emotions, thereby improving recognition accuracy and reasoning consistency. In contrast, constrained by a fixed single-step forward pass, the baseline model struggles to deeply comprehend fine-grained cues, not only producing an incorrect prediction but also exhibiting clear logical contradictions during the understanding process. Additional generalization and visualization results are presented in \textbf{Appendix~C} and \textbf{Appendix~D} of the Supplementary Material.

\section{Conclusion}
We propose EmoLoop, a looped vision-language model for emotion recognition and understanding that expands multimodal representation and reasoning depth through parameter-shared internal iteration without introducing additional backbone layer parameters. Based on inter-layer representation similarity analysis, we construct loop blocks in the middle-to-late visual encoder layers and middle language decoder layers, combining loop adapters and selective gates for iteration-specific conditioning and adaptive updates. We develop a three-stage training strategy to progressively adapt the model to the looped architecture and refine its reasoning for emotion tasks. Furthermore, a token-level early-exit mechanism based on a lightweight confidence head allocates loop depth according to prediction needs, reducing redundant iterations while preserving the computation required for critical tokens. Experiments on EmoAnalysis demonstrate that EmoLoop outperforms comparison methods in both emotion recognition and understanding quality, while general multimodal evaluations and ablation studies further validate the effectiveness of the training strategy and module design. EmoLoop highlights the value of internal iterative refinement in emotion tasks, offering a new avenue for affective modeling that balances reasoning capability and computational efficiency.

\bibliographystyle{IEEEtran}
\bibliography{main}

\appendices

\section{Forward Computation Procedure of Looped Architecture}
\label{app: algorithm}

\begin{algorithm}[h]
\small
\caption{Joint Looped Architecture Forward Pass}
\label{alg:joint_loop}
\begin{algorithmic}[1]
\Require Visual input $v$, text context $s$
\Ensure Prediction logits $\ell$
\Statex \textit{Notation:}
    $A_{\mathrm{enc/dec}}$: loop adapter;
    $G_{\mathrm{enc/dec}}$: Gate MLP.
\Statex \hspace{\algorithmicindent}
    $\mathrm{enc/dec}$ indicates encoder/decoder-specific modules.

\Function{LoopForward}{$U, F, A, G, C_{L+1}, C_{L+2}$}
    \State $U_{L+1} \gets F(A(U,C_{L+1}))$
    \State $\widetilde{U}_{L+2} \gets
        F(A(U_{L+1},C_{L+2}))$
    \State $\Delta U \gets
        \widetilde{U}_{L+2}-U_{L+1}$
    \State $\alpha \gets
        \operatorname{sigmoid}
        \left(G(\Delta U)\right)$
    \State \Return $U_{L+1}+\alpha\odot\Delta U$
\EndFunction

\State $Z_L \gets
    \operatorname{EncoderPrefix}
    (\operatorname{VisualEmbed}(v))$
\State $Z_{L+2} \gets \Call{LoopForward}{
    Z_L,F^{\mathrm{enc}}_{\phi},
    A_{\mathrm{enc}},G_{\mathrm{enc}},
    C^{\mathrm{enc}}_{L+1},C^{\mathrm{enc}}_{L+2}}$
    \Comment{Reuse encoder layers $[m_v,n_v]$}
\State $V \gets
    \operatorname{VisualProjector}
    (\operatorname{EncoderSuffix}(Z_{L+2}))$

\State $X \gets
    \operatorname{BuildMultimodalSequence}
    (V,\operatorname{TextEmbed}(s))$
\State $H_L \gets \operatorname{DecoderPrefix}(X)$
\State $H_{L+2} \gets \Call{LoopForward}{
    H_L,F^{\mathrm{dec}}_{\theta},
    A_{\mathrm{dec}},G_{\mathrm{dec}},
    C^{\mathrm{dec}}_{L+1},C^{\mathrm{dec}}_{L+2}}$
    \Comment{Apply causal attention in both iterations}
\State $\ell \gets
    \operatorname{LMHead}
    (\operatorname{OutputBlock}(H_{L+2}))$
\State \Return $\ell$

\end{algorithmic}
\end{algorithm}


Algorithm~\ref{alg:joint_loop} details the forward pass of the joint looped architecture. Both the encoder and decoder follow the unified \textsc{LoopForward} routine, which executes a shared loop block twice with iteration-specific adapter conditioning and selective gate fusion. Given visual input $v$ and text context $s$, visual representations are iteratively refined over encoder layers $[m_v, n_v]$, projected and combined with text embeddings, and processed through causal-attention decoder iterations to produce prediction logits $\ell$. During training, $s$ includes the prompt and ground-truth target text, with target prediction performed using causal attention and shifted label alignment.

\section{KV Cache Management for Early Exit}
\label{app:kv_cache}

Token-level early exit allows different tokens to terminate at different iterations, potentially leaving missing KV states in deeper iterations. During the first iteration, each token attends to the corresponding first-iteration KV states. During the second iteration, we use the second-iteration KV states of preceding tokens when available and reuse their first-iteration counterparts otherwise. This cross-iteration cache reuse avoids recomputing skipped iterations, thereby reducing redundant computation and improving inference efficiency.

\begin{figure}[t]
\centering
\includegraphics[width=1\columnwidth]{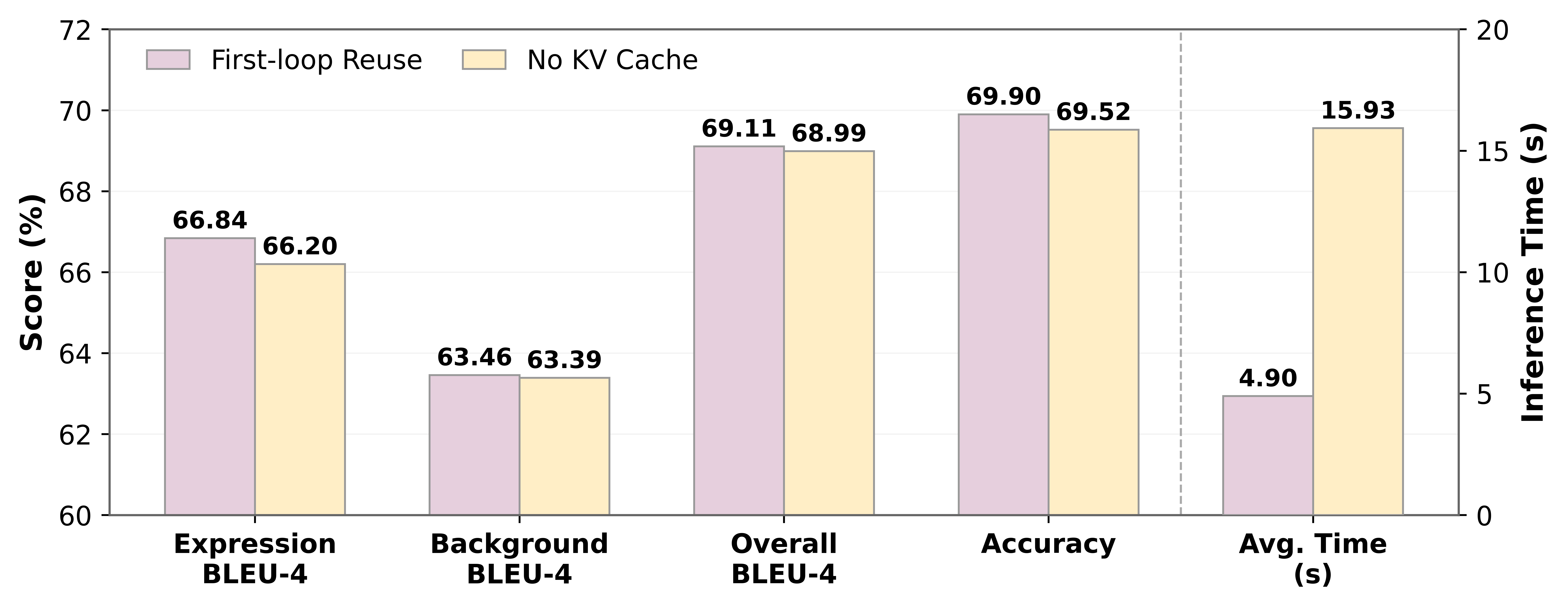}
\vspace{-2em}
\caption{Comparison of KV cache strategies under the same
early-exit setting in terms of prediction performance
and average inference time per sample.}
\vspace{-0.8em}
\label{fig:kv_cache_comparison}
\end{figure}

To investigate the effect of KV caching on inference efficiency, we compare two strategies: No KV Cache, which recomputes historical states at each decoding step, and First-loop Reuse, which reuses first-iteration KV states when their second-iteration counterparts are unavailable. As shown in Fig.~\ref{fig:kv_cache_comparison}, First-loop Reuse achieves comparable or slightly better BLEU-4 scores across all three description types and emotion recognition accuracy, while reducing the average inference time per sample from $15.93$ s to $4.90$ s. This suggests that reusing KV states across iterations provides an effective means of avoiding redundant computation while preserving the predictive capability of EmoLoop. Building upon this observation, we leave the exploration of more efficient KV cache designs tailored to looped architectures~\cite{zheng2026breaking} for future work.


\begin{table}[t]
\centering
\small
\vspace{-0.9em}
\caption{Generalization of EmoLoop across different backbone models on emotion understanding and recognition tasks.}
\label{tab:backbone_comparison}
\setlength{\tabcolsep}{2.5pt}
\renewcommand{\arraystretch}{1.08}
\resizebox{1\columnwidth}{!}{
\begin{tabular}{lcccc}
\toprule
\textbf{Method} & \textbf{BLEU-4} & \textbf{ROUGE-L} & \textbf{METEOR} & \textbf{SBS} \\
\midrule
\multicolumn{5}{c}{Expression} \\
\midrule
Qwen3-VL-2B-Instruct & 64.52 & 52.64 & 57.63 & 86.97 \\
EmoLoop (Qwen3)      & 66.84 & 54.75 & 59.20 & 88.48 \\
Qwen3.5-2B          & 67.34 & 56.33 & 60.76 & 88.57 \\
EmoLoop (Qwen3.5)   & 68.15 & 57.82 & 61.83 & 89.03 \\
\midrule
\multicolumn{5}{c}{Background} \\
\midrule
Qwen3-VL-2B-Instruct & 61.43 & 47.89 & 51.23 & 87.23 \\
EmoLoop (Qwen3)      & 63.46 & 50.67 & 53.86 & 88.45 \\
Qwen3.5-2B          & 64.10 & 51.69 & 54.43 & 88.68 \\
EmoLoop (Qwen3.5)   & 64.75 & 52.82 & 55.52 & 89.21 \\
\midrule
\multicolumn{5}{c}{Overall} \\
\midrule
Qwen3-VL-2B-Instruct & 67.80 & 48.07 & 49.15 & 86.08 \\
EmoLoop (Qwen3)      & 69.11 & 49.56 & 50.91 & 86.81 \\
Qwen3.5-2B          & 69.58 & 50.73 & 52.14 & 86.84 \\
EmoLoop (Qwen3.5)   & 70.21 & 52.29 & 53.28 & 87.50 \\
\midrule
\multicolumn{5}{c}{Recognition} \\
\midrule
\textbf{Method} & \textbf{Acc.} & \textbf{Pre.} & \textbf{Rec.} & \textbf{F1} \\
\midrule
Qwen3-VL-2B-Instruct & 66.70 & 50.85 & 45.94 & 46.61 \\
EmoLoop (Qwen3)      & 69.90 & 56.91 & 49.75 & 50.79 \\
Qwen3.5-2B          & 68.98 & 46.77 & 45.59 & 44.89 \\
EmoLoop (Qwen3.5)   & 72.02 & 56.55 & 53.41 & 53.48 \\
\bottomrule
\end{tabular}
}
\vspace{-0.8em}
\end{table}

\section{Generalization Validation of EmoLoop}
\label{app: Generalization}
To validate the generalization of EmoLoop, we conduct experiments across different backbone models, with the results reported in TABLE~\ref{tab:backbone_comparison}. The evaluation covers both emotion understanding and recognition, using four representative metrics (BLEU-4, ROUGE-L, METEOR, and SBS) across the expression, background, and overall response dimensions. The results show that regardless of the backbone model, EmoLoop improves upon the corresponding baseline across all understanding and recognition metrics. Meanwhile, EmoLoop (Qwen3.5) based on Qwen3.5-2B further surpasses EmoLoop (Qwen3) in overall performance, particularly achieving higher recognition accuracy and macro-averaged F1. These results confirm that EmoLoop exhibits strong cross-backbone generalization and continuously enhances emotion recognition and understanding performance as backbone capability increases.

\begin{figure*}[t]
\centering
\includegraphics[width=0.97\textwidth]{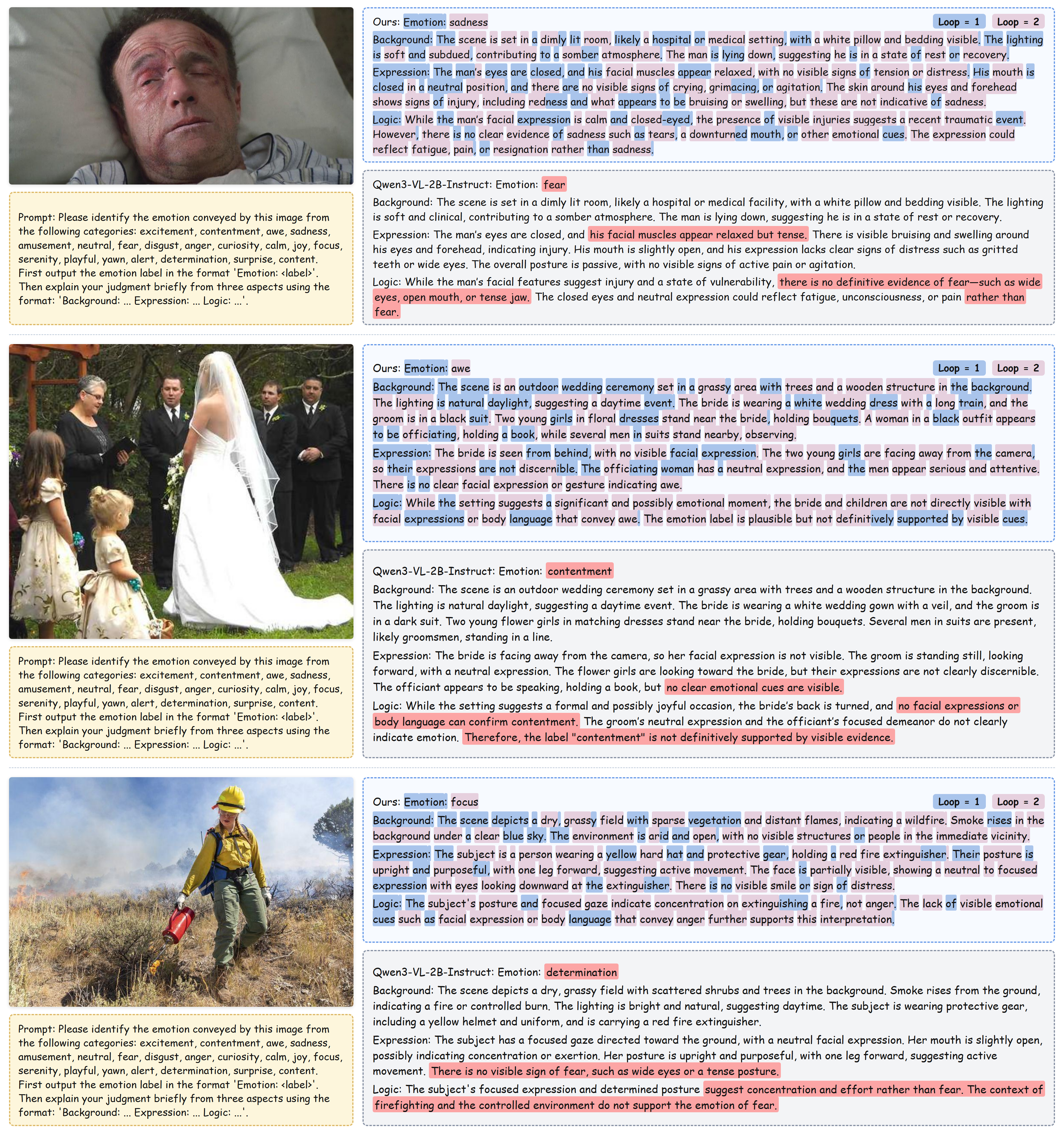}
\vspace{-0.8em}
\caption{Additional visualization analysis comparing EmoLoop and Qwen3-VL-2B-Instruct.}
\vspace{-0.8em}
\label{fig:more_visualization}
\end{figure*}

\section{Additional Visualization Analysis}
\label{app: visualization}
Fig.~\ref{fig:more_visualization} further visualizes the reasoning processes of EmoLoop and the trained Qwen3-VL-2B-Instruct. Across these examples, EmoLoop accurately identifies the target emotion even when the visual cues are ambiguous, and consistently exhibits a token-level adaptive looping pattern: formatting tokens and routine background descriptions frequently trigger early exit, whereas core emotion labels and key semantic reasoning tend to invoke deeper loops for further contextual refinement. In contrast, the baseline model misclassifies all three cases and exhibits inconsistencies between its predicted labels and supporting explanations, occasionally drifting toward irrelevant emotions. Taken together, these additional results further illustrate EmoLoop's advantages in balancing computational efficiency, recognition accuracy, and reasoning coherence across diverse and complex emotional scenarios.

\vfill

\end{document}